\documentclass[10pt,letterpaper,twocolumn]{article}
\PassOptionsToPackage{table}{xcolor}
\usepackage[utf8]{inputenc}
\usepackage[T1]{fontenc}
\usepackage[numbers,sort&compress,square]{natbib}

\usepackage{amsmath,amsfonts,bm}

\def\eqref#1{equation~\ref{#1}}

\def\1{\bm{1}}

\DeclareMathAlphabet{\mathsfit}{\encodingdefault}{\sfdefault}{m}{sl}
\SetMathAlphabet{\mathsfit}{bold}{\encodingdefault}{\sfdefault}{bx}{n}

\usepackage{booktabs,multirow,amssymb,amsthm,mathtools}
\usepackage{microtype}
\usepackage[table]{xcolor}
\usepackage{graphicx,subcaption,enumitem}
\usepackage{algorithm,algorithmic}
\usepackage{tikz}
\usepackage{titlesec}
\usepackage{xurl}
\usepackage[hidelinks]{hyperref}
\hypersetup{
  allcolors=black,
  pdftitle={Not All Tokens Deserve Equal Resolution: Score-Adaptive Indexing for Sparse Attention in Long-Context LLMs},
  pdfsubject={SCALE: adaptive hierarchical indexing for long-context sparse attention},
  pdfkeywords={large language models, sparse attention, hierarchical indexing, long context},
  pdfauthor={}
}
\definecolor{oursgreen}{RGB}{218,235,214}
\usetikzlibrary{arrows.meta,positioning}
\allowdisplaybreaks
\usepackage{scale_preprint}

\newtheorem{proposition}{Proposition}

\newcommand{\method}{SCALE}
\newcommand{\methodlong}{Score-Adaptive Indexing for Long-Context LLMs}

\newcommand{\nEvalRows}{748}

\newcommand{\nLayers}{11}

\newcommand{\EteDsaTtft}{{20.963}}
\newcommand{\EteDsaTpot}{{15.066}}

\newcommand{\EteHisaTtft}{{12.454}}
\newcommand{\EteHisaTpot}{{14.487}}

\newcommand{\EteHisaOneTwoEightTtft}{{12.230}}

\newcommand{\EteRelaxedSEightTtft}{{13.120}}
\newcommand{\EteRelaxedSEightTpot}{{13.855}}
\newcommand{\EteRelaxedSEightTtftGain}{{37.4}}

\newcommand{\EteRelaxedTtft}{{12.960}}
\newcommand{\EteRelaxedTpot}{{14.130}}
\newcommand{\EteRelaxedTtftGain}{{38.2}}

\makeatletter
\renewcommand{\eqref}[1]{\textup{\tagform@{\ref{#1}}}}
\makeatother

\title{Not All Tokens Deserve Equal Resolution: Score-Adaptive\\
Indexing for Sparse Attention in Long-Context LLMs}
\author{%
  \byteheadingfont\bfseries\fontsize{11.5}{15}\selectfont Yanlin Qi\textsuperscript{1}\quad
  Jingze Shi\textsuperscript{2}\quad
  Sijie Dong\textsuperscript{1}\quad
  Baotong Lu\textsuperscript{3}\\[4pt]
  Guang Liu\textsuperscript{4}\quad
  Botao Peng\textsuperscript{5,$\dagger$}\quad
  Themis Palpanas\textsuperscript{1}\\[8pt]
  \byteaffiliationfont\mdseries\fontsize{10}{13}\selectfont
  \textsuperscript{1}Universit\byteacutee{} Paris Cit\byteacutee{}\quad
  \textsuperscript{2}HKUST (GZ)\quad
  \textsuperscript{3}Microsoft Research Asia\\[3pt]
  \textsuperscript{4}BAAI\quad
  \textsuperscript{5}Chinese Academy of Sciences%
}
\hypersetup{pdfauthor={Yanlin Qi, Jingze Shi, Sijie Dong, Baotong Lu, Guang Liu, Botao Peng, Themis Palpanas}}

\date{}

\begin{document}

\raggedbottom

\twocolumn[{
\begin{@twocolumnfalse}
\maketitle

\begin{abstract}
Indexer-based sparse attention reduces the cost of the main attention
operator by retrieving only a small subset of the context, but the indexing
stage itself is expensive for long sequence lengths.
Hierarchical indexing reduces this cost by representing contiguous regions
with compact summaries and refining only selected candidates.
However, fixed-size partitions assume that every region can be represented
equally well by one summary.
While mean pooling is reliable when nearby keys are
similar, it can obscure important token-level variation when they are not.
We introduce \method{} (\methodlong), a training-free hierarchical index that
improves summary fidelity under a fixed budget by adapting which tokens are
grouped together.
For a fixed chunk, the mean key minimizes squared reconstruction error.
For the DSA scoring function used in our evaluation, we further show that key
dispersion controls an upper bound on the score approximation error induced
by mean pooling.
\method{} therefore splits high-dispersion regions into more chunks and
merges homogeneous neighbors, while retaining the original mean representation
and token-level indexer for exact refinement.
Using the same number of chunks, \method{} improves Top-$2{,}048$
candidate recall over fixed-block indexing by $0.32$--$2.37$ percentage
points while consistently reducing score approximation error.
{At a nominal average chunk length of 64 tokens,} \method{}-$64$ improves pooled
RULER accuracy from {$65.6$ to $83.5$} and LongBench-v2 accuracy from
$46.4$ to $50.4$ over fixed-block HISA-64.
On the 128K serving workload, the same configuration matches DSA on
LongBench-v2 ($50.4$) and {reduces TTFT by
\EteRelaxedSEightTtftGain{}\% relative to flat DSA (DeepSeek Sparse
Attention), from \EteDsaTtft{}~s to \EteRelaxedSEightTtft{}~s.}
\end{abstract}
\end{@twocolumnfalse}
}]

\section{Introduction}
\label{sec:intro}

Long-context LLMs increasingly rely on sparse attention to avoid attending to
the entire history at every layer.
Many recent sparse-attention designs first use a lightweight indexer to select
a small subset of relevant context, then apply the more expensive attention
operator only to the selected tokens.
DSA~\citep{deepseekai2025deepseekv32pushingfrontieropen} performs fine-grained
token-level retrieval.
QSA~\citep{qiu2026designqwen38nextarchitectureevaluation} reduces indexing
cost by scoring fixed-size compressed micro-blocks.
HISA~\citep{xu2026hisa} and
LongCat-HI~\citep{zan2026longcatsparseattention} use coarse-to-fine retrieval
over fixed blocks or pages.
These systems reduce attention work, but share a hidden assumption: every
region of the sequence is equally easy to summarize.

Uniform partitioning ignores that regions differ in how well they can be summarized. When nearby index keys are similar, a mean key can represent many tokens; when they vary, averaging may obscure important token-level structure and cause relevant regions to be discarded before refinement.
We refer to this chunk granularity as \emph{indexing resolution}: smaller
chunks provide finer resolution, while larger chunks provide coarser
resolution.
Increasing the number of summaries would provide fine
resolution everywhere, but it would also lengthen the coarse scan and raise
indexing cost.

Under a fixed summary budget, resolution must therefore be allocated
selectively. This leads to a simple question:
\emph{under a fixed number of summaries, where should indexing resolution be
spent?}

\newcommand{\OverviewToyFixedTotal}{2.344}
\newcommand{\OverviewToyFixedOne}{0.969}
\newcommand{\OverviewToyFixedTwo}{1.375}
\newcommand{\OverviewToyFixedThree}{0.000}
\newcommand{\OverviewToyAdaptiveTotal}{0.375}
\newcommand{\OverviewToyAdaptiveOne}{0.000}
\newcommand{\OverviewToyAdaptiveTwo}{0.375}
\newcommand{\OverviewToyAdaptiveThree}{0.000}
\newcommand{\OverviewToyShiftedTotal}{1.223}
\newcommand{\OverviewToyPartitionCount}{253}

\begin{figure*}[t]
    \centering
    \includegraphics[width=0.88\linewidth]{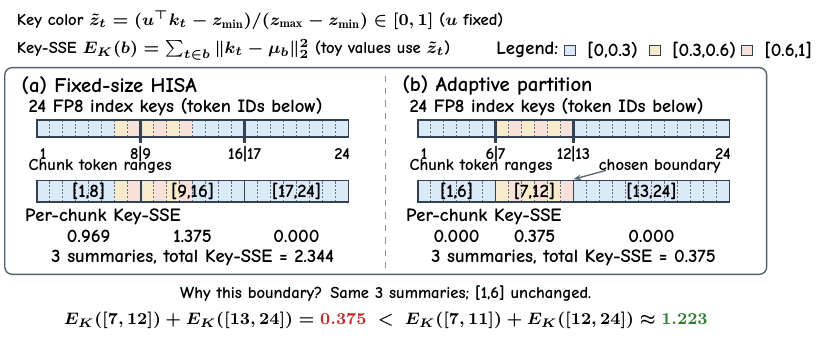}
    \caption{Adaptive boundaries improve mean-summary fidelity at the same
    three-summary budget. Labels $[a,b]$ are inclusive token ranges sharing
    one mean summary. For these toy keys, minimizing total Key-SSE over three
    contiguous chunks gives cuts after tokens $6$ and $12$, reducing Key-SSE
    from $\OverviewToyFixedTotal$ (fixed length-$8$ chunks) to
    $\OverviewToyAdaptiveTotal$.}
    \label{fig:overview}
\end{figure*}

Figure~\ref{fig:overview} shows a toy instance of this allocation.
Our answer starts from the summary itself.
We use one mean key per chunk as a practical balance between
representation quality and serving cost. With one stored vector per chunk,
mean pooling matches HISA's storage and scoring cost while minimizing squared
reconstruction error.
\method{} therefore keeps mean pooling and optimizes which tokens share each
mean.
We measure how reliably a mean represents its chunk using Key-SSE, the sum of
squared deviations of the stored index keys from their mean.
Low Key-SSE indicates that many tokens can share one summary; high Key-SSE
indicates that finer grouping may be needed.
For the DSA scoring function used in our evaluation, we show that key
dispersion controls an upper bound on the score approximation error introduced
by mean pooling (Section~\ref{sec:key-score}).
Because this statistic depends only on stored keys, it can be computed before
future queries arrive.
The bound is a partitioning surrogate, not a Top-$K$ guarantee.

We therefore introduce \method{}, a training-free hierarchical index
with variable-length chunks under a fixed summary capacity.
{The exact-count reference meets the requested count; the
relaxed serving path can use fewer summaries.}
\method{} first splits high-dispersion regions into smaller chunks.
It then merges neighboring chunks whose shared mean adds the least squared
error, following Ward's criterion~\citep{ward1963hierarchical}, until it
reaches the target number of summaries.
The resulting intervals have variable lengths but retain the same mean-key
representation as fixed-block indexing.
At query time, \method{} scores these summaries, expands the selected chunks
up to a fixed token budget, and rescores their tokens with the original
indexer.
Thus, \method{} changes neither model weights nor the sparse-attention
interface; it changes only which tokens share a summary.

\begin{figure*}[t]
    \centering
    \begin{subfigure}[t]{0.46\textwidth}
    \centering
    \includegraphics[width=\linewidth]{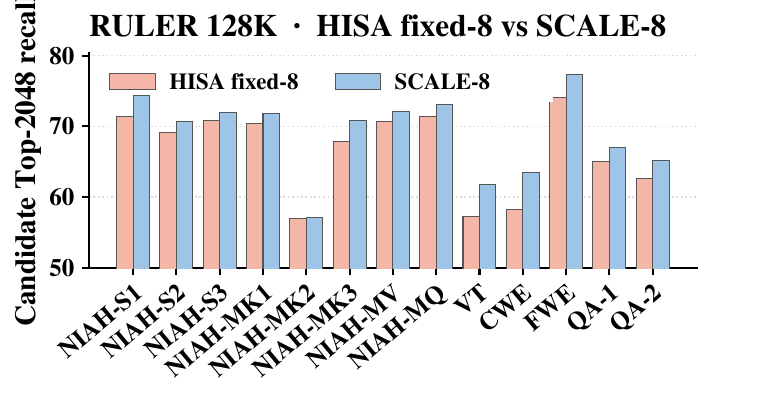}
    \caption{Matched-summary retrieval fidelity.}
    \label{fig:ruler-fixed8-adaptive}
    \end{subfigure}\hfill
    \begin{subfigure}[t]{0.51\textwidth}
    \centering
    \includegraphics[width=\linewidth]{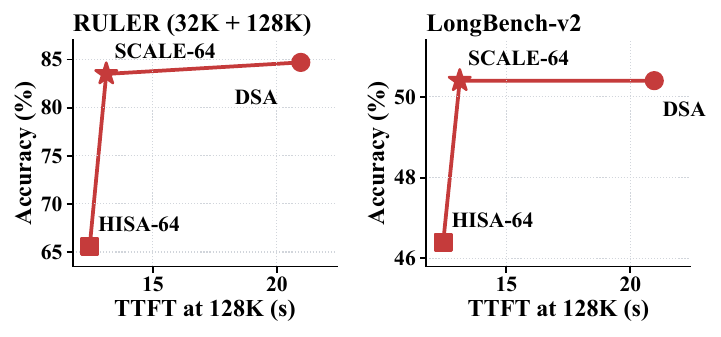}
    \caption{{Downstream quality versus TTFT.}}
    \label{fig:quality-latency-pareto}
    \end{subfigure}
    \caption{Matched-budget retrieval fidelity and downstream
    quality versus TTFT at 128K. Left: adaptive $N/8$ boundaries improve recall
    over fixed length-$8$ chunks. {Right: downstream quality
    versus TTFT for DSA, HISA-64, and SCALE-64; upper left is better.}}
    \label{fig:intro-results}
\end{figure*}

Across matched $N/8$, $N/32$, $N/64$, and $N/128$ summary budgets on 128K
RULER traces, adaptive partitioning improves Top-$2{,}048$ candidate recall
over fixed blocks by $0.32$--$2.37$ percentage points under the same
$8{,}192$-token refinement budget, while consistently reducing score
approximation error.
At the matched $N/64$ budget, \method{}-$64$ improves
pooled RULER accuracy from {$65.6$ to $83.5$} and LongBench-v2 accuracy from
$46.4$ to $50.4$ over HISA-64.
{TTFT is
\EteRelaxedSEightTtft{} versus \EteHisaTtft{} seconds for HISA-64,
while decode TPOT is lower (\EteRelaxedSEightTpot{} versus
\EteHisaTpot{} milliseconds).}
Relative to flat DSA, the same configuration matches LongBench-v2 ($50.4$)
and reduces 128K TTFT from \EteDsaTtft{} to
\EteRelaxedSEightTtft{} seconds.
Figure~\ref{fig:intro-results} summarizes the matched-budget retrieval gain
(Figure~\ref{fig:ruler-fixed8-adaptive}) and the downstream trade-off between
quality and latency (Figure~\ref{fig:quality-latency-pareto}).

We address a limitation of fixed-size hierarchical sparse-attention indexing:
under a fixed summary budget, different regions of a long context may require
different indexing resolutions to be represented faithfully.
Our contributions are the following:

\begin{enumerate}[leftmargin=1.4em,itemsep=0.25em]

\item  A query-independent criterion for deciding where finer indexing is needed: we use Key-SSE to measure how faithfully a chunk is represented by its mean key,
and show for the DSA scoring function that this quantity controls an upper bound
on the score error introduced by mean pooling.

\item A fixed-budget indexing algorithm for turning this criterion into adaptive chunk boundaries: 
SCALE allocates more boundaries to high-Key-SSE regions and removes redundant
boundaries using Ward merging until the target number of summaries is reached.
The resulting chunks are then selected under a fixed token budget and exactly
rescored by the original token-level indexer.

\item {Serving implementation and empirical trade-offs:} We implement and evaluate \method{} end to end with incrementally
updated Key-SSE trees and CUDA-graph-compatible GPU kernels for partitioning
and candidate selection.
Across $N/8$--$N/128$ budgets, candidate recall improves by
$0.32$--$2.37$ percentage points over fixed blocks. At $N/64$,
\method{}-$64$ raises pooled RULER accuracy from {$65.6$ to $83.5$} over
HISA-64, matches DSA on LongBench-v2 ($50.4$), and reduces
{TTFT by \EteRelaxedSEightTtftGain{}\% relative to DSA.}
\end{enumerate}

\section{Background}
\label{sec:background}
\subsection{Indexer Setup}
\label{sec:setup}

{Multi-head Latent Attention (MLA) reduces KV-cache memory by storing
compressed latent states, as used in DeepSeek-V2/V3
~\citep{deepseekai2024deepseekv2,deepseekai2025deepseekv3technicalreport},
Kimi K2~\citep{kimiteam2025kimik2}, and GLM-5~\citep{glm5team2026glm5}.
DeepSeek Sparse Attention (DSA), used in DeepSeek-V3.2 and GLM-5,
employs a trained auxiliary indexer to select a token set shared across
query heads~\citep{deepseekai2025deepseekv32pushingfrontieropen,glm5team2026glm5}.
In MLA's multi-query attention (MQA) mode, these heads share latent KV
entries; independent per-head Top-$K$ selection can enlarge the union of
entries to retrieve.
In DeepSeek-V3.2, the indexer aggregates $H=64$ indexer-head contributions
into one relevance score per historical token.}
Let $q_{i,h}\in\mathbb{R}^{D}$ be head $h$ of query token $i$,
$k_t\in\mathbb{R}^{D}$ the shared index key at historical position $t$, and
$w_{i,h}\in\mathbb{R}$ the learned head weight.
The production indexer score is
\begin{equation}
\label{eq:indexer}
I(i,t)=\sum_{h=1}^{H}w_{i,h}\,
\mathrm{ReLU}(q_{i,h}^{\top}k_t).
\end{equation}
{DSA evaluates Eq.~\eqref{eq:indexer} for every visible key and returns a
shared Top-$K$ token set, with $D=128$ and $K=2{,}048$ in DeepSeek-V3.2.}
This flat scan is exact but linear in the prefix length for every query.

HISA~\citep{xu2026hisa} uses the fixed-block hierarchy shown
in Figure~\ref{fig:overview}(a). It mean-pools one key per block, ranks the
pooled summaries, expands the highest-ranked blocks to a token budget $C$,
and evaluates Eq.~\eqref{eq:indexer} exactly inside that candidate set before
returning Top-$K$.
Figure~\ref{fig:overview}(b) shows how SCALE keeps this
coarse-to-fine interface but replaces fixed blocks with variable-length
chunks.
Its partition is built once from index keys, independently
of the current query, and is reused by subsequent queries.
SCALE preserves the exact DSA score during token-level
refinement; candidate budgets and exact sink/recent guards are specified in
Section~\ref{sec:protocol}.

\section{Method}
\label{sec:method}

\subsection{Key-SSE objective and score-error bound}
\label{sec:key-sse}
This subsection develops the query-independent signal that
SCALE uses to place chunk boundaries. We first measure how well one mean
represents a span, then derive a shared split--merge cost, and finally connect
that key-space objective to DSA score error.
For a contiguous interval $b$, define its mean $\mu_b$ and key-space sum of
squared errors (Key-SSE) $E_K(b)$ by
\begin{equation}
\label{eq:key-sse}
\begin{aligned}
\mu_b&=\frac{1}{|b|}\sum_{t\in b}k_t,\\
E_K(b)&=\sum_{t\in b}\lVert k_t-\mu_b\rVert_2^2\\
&=\sum_{t\in b}\lVert k_t\rVert_2^2-|b|\lVert\mu_b\rVert_2^2.
\end{aligned}
\end{equation}
Key-SSE measures the total squared deviation of the stored
index keys from the chunk mean. A smaller value means that the mean represents
the chunk more faithfully. We use this quantity as the P-key partitioning
criterion.
For fixed $b$, $\mu_b$ is squared-error-optimal among one-vector key
summaries, but not necessarily for Top-$K$ retrieval.
Unlike a query-conditioned score field, $E_K$ can be constructed while the
index-key cache is written and remains valid for every future query; its
sufficient statistics are the count, vector sum, and squared norm.
We divide the indexed prefix into complete $256$-token spans
and build an independent dyadic tree for each span. A tree's root node
represents all $256$ tokens in the span, while its leaves represent individual
tokens. This tree root is distinct from the $8{,}192$-token SGLang prefill
chunk used by the serving pipeline; each complete prefill chunk contains
$32$ such roots.
The residual suffix shorter than one root is kept in the exact local region.
Adaptive chunks do not cross root boundaries, so extending
the indexed prefix creates only new trees: existing nodes are reused
bit-for-bit, and only the new roots are built.

To decide which adjacent chunks to merge, SCALE uses the Ward
cost as its merge criterion. For a pair of adjacent chunks, this cost is
exactly the increase in Key-SSE caused by replacing their two means with a
joint mean~\citep{ward1963hierarchical}.
\begin{equation}
\label{eq:ward-key}
\Delta_K(a,b)=
\frac{|a||b|}{|a|+|b|}\lVert\mu_a-\mu_b\rVert_2^2\geq 0.
\end{equation}
The same quantity is the Key-SSE reduction obtained by
splitting a parent into its children. Using it for both operations aligns the
two construction stages: splitting adds boundaries with large Key-SSE
reductions, while merging removes boundaries with the smallest Ward costs.

\noindent\textbf{Score-error bound.}
\label{sec:key-score}
The role of Key-SSE in SCALE is to identify chunks whose
mean is likely to distort the DSA indexer score. The following proposition
formalizes this connection.

\begin{proposition}[Lipschitz bound for DSA mean pooling]
\label{prop:key-sse-score}
For query position $i$, let
$A_i=\sum_{h=1}^{H}|w_{i,h}|\lVert q_{i,h}\rVert_2$.
For every chunk $b$, the root-mean-square score error satisfies
\begin{equation}
\label{eq:score-bound-rms}
\begin{aligned}
&\left(\frac{1}{|b|}\sum_{t\in b}
 \left|I(i,t)-I(i,\mu_b)\right|^2\right)^{1/2}\\
&\hspace{3em}\leq A_i\sqrt{\frac{E_K(b)}{|b|}} .
\end{aligned}
\end{equation}
For any partition $P$ of the $N$ historical tokens, the global squared error
satisfies
\begin{equation}
\label{eq:score-bound-global}
\begin{aligned}
&\frac{1}{N}\sum_{b\in P}\sum_{t\in b}
\left|I(i,t)-I(i,\mu_b)\right|^2\\
&\hspace{3em}\leq \frac{A_i^2}{N}\sum_{b\in P}E_K(b).
\end{aligned}
\end{equation}
\end{proposition}

Proposition~\ref{prop:key-sse-score} motivates SCALE's partition objective.
Both construction stages act on the quantity on the right-hand side of
Eq.~\eqref{eq:score-bound-global}: splitting favors boundaries that reduce
$E_K$, while Ward merging removes the adjacent boundary with the smallest
increase in $E_K$.
Among partitions with the same summary budget, a lower total Key-SSE therefore
lowers the right-hand side of the bound for every query; only the
multiplicative factor $A_i$ depends on the query.
Appendix~\ref{app:key-sse-proof} gives the proof and extends the result to the
requantized FP8 summaries used by the implementation.

\subsection{Fixed-budget adaptive partitioning}
\label{sec:dp}

\begin{figure*}[t]
\centering
\includegraphics[width=\linewidth]{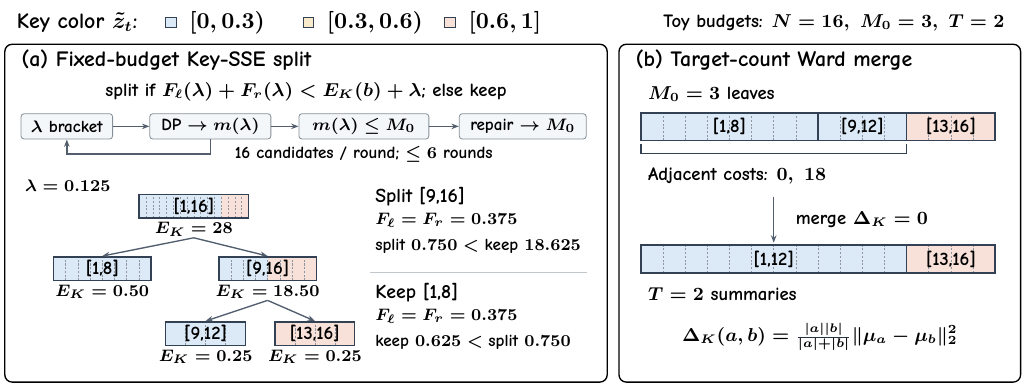}
\caption{Fixed-budget adaptive partitioning.
(a) Fixed-budget Key-SSE split builds $M_0$ leaves under a split penalty.
(b) Target-count Ward merge removes the cheapest boundaries until $T$
summaries remain. Colors denote projected key values.}
\label{fig:split-toy}
\end{figure*}

Figure~\ref{fig:split-toy} shows the two stages of
fixed-budget adaptive partitioning: (a)~\emph{Fixed-budget Key-SSE split}
creates $M_0$ candidate intervals, and (b)~\emph{Target-count Ward merge}
reduces them to $T$ summaries.
The reference budgets are $M_0=N/8$ leaves and $T=N/64$ summaries.
Section~\ref{sec:protocol} defines the S$x$/M$y$ names for these serving
configurations.

\noindent\textbf{Fixed-budget Key-SSE split.}
Figure~\ref{fig:split-toy}(a) combines a search for the
leaf penalty $\lambda$, a Key-SSE dynamic program, and exact-count repair.
The dynamic program allocates candidate boundaries to regions where they
most reduce Key-SSE.
For a tree node $b$ with children $\ell$ and $r$, the penalized dynamic
program is
\begin{equation}
\label{eq:dp}
\begin{aligned}
F_b(\lambda)=\min\{&E_K(b)+\lambda,\\
                  &F_{\ell}(\lambda)+F_r(\lambda)\}.
\end{aligned}
\end{equation}
For a fixed $\lambda$, Eq.~\eqref{eq:dp} is evaluated
bottom-up: the first term keeps $b$ as one interval, and the second splits it
recursively. The explicit decision shown above the tree in
Figure~\ref{fig:split-toy}(a) is
\begin{equation}
\label{eq:split-rule}
\begin{gathered}
\mathrm{split}\ b\quad\Longleftrightarrow\\
\underbrace{F_\ell(\lambda)+F_r(\lambda)}_{\text{split cost}}
<\underbrace{E_K(b)+\lambda}_{\text{keep cost}}.
\end{gathered}
\end{equation}
Otherwise, including equal costs, keep $b$.
If both children remain unsplit, $F_c(\lambda)=E_K(c)+\lambda$ for
$c\in\{\ell,r\}$, and this comparison simplifies to
\[
E_K(b)-E_K(\ell)-E_K(r)>\lambda.
\]
Thus the Key-SSE reduction must exceed the penalty for one extra interval
in this direct two-child case. If either child is further partitioned,
Eq.~\eqref{eq:split-rule} uses its optimized subtree cost instead.
The three-level tree in Figure~\ref{fig:split-toy}(a) labels every interval's
$E_K$. At $\lambda=0.125$, $[9,16]$ splits because $0.750<18.625$,
while $[1,8]$ is kept because $0.625<0.750$. Its three terminal intervals
already meet the toy budget $M_0=3$, so repair is unnecessary.

The resulting leaf count $m(\lambda)$ is non-increasing
in $\lambda$.
The upper flow in Figure~\ref{fig:split-toy}(a) searches this penalty by
evaluating $16$ candidates in parallel per round and narrowing the bracket
around the first feasible count $m(\lambda)\leq M_0$. After at most six
rounds, it selects the feasible endpoint and, if needed, adds the
highest-gain available splits until the count is exactly $M_0$.
Appendix~\ref{app:algorithms} and Algorithm~\ref{alg:partition} give the
bracket initialization, parallel evaluation, repair details, and complete
pseudocode.

{For each fixed $\lambda$, the DP globally minimizes
$\sum_b E_K(b)+\lambda|P|$ over the admissible dyadic-forest partitions.
If it returns exactly $M_0$ intervals, that partition also globally minimizes
Key-SSE at fixed $M_0$ within this space. Greedy count repair need not preserve
that optimality, and subsequent Ward merging is also greedy.
Appendix~\ref{app:optimality} gives a computable fixed-$M_0$ lower bound and
repair-gap certificate; neither is a global-optimality guarantee for the
final merged partition or the relaxed serving path.}

\noindent\textbf{Target-count Ward merge.}
\label{sec:merge}
Figure~\ref{fig:split-toy}(b) reduces the $M_0$ split
intervals to $T$ summaries. Each round computes the adjacent Ward costs
in Eq.~\eqref{eq:ward-key}, forms a deterministic non-overlapping matching
among the cheapest eligible edges, and merges without overshooting $T$.
Costs are recomputed on the new adjacency. In the toy example, the two
costs are $0$ and $18$; merging $[1,8]$ with $[9,12]$ removes the
zero-cost boundary and reaches $T=2$. Four non-empty rounds suffice in our
full-size traces. Algorithm~\ref{alg:partition} in
Appendix~\ref{app:algorithms} gives the complete construction.

\subsection{Fixed-shape serving path}
\label{sec:selector}

\begin{figure*}[t]
\centering
\includegraphics[width=\linewidth]{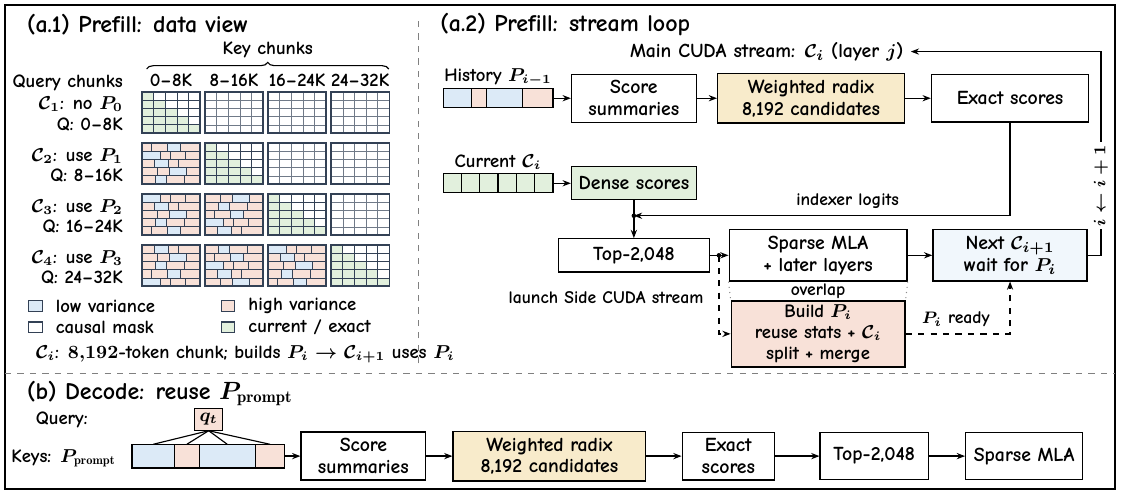}
\caption{Fixed-shape serving path.
(a.1) Prefill: data view: rows are query chunks $\mathcal C_i$ and columns
are key chunks.
(a.2) Prefill: stream loop.
(b) Decode with a fixed prompt partition.}
\label{fig:runtime-framework}
\end{figure*}

Figure~\ref{fig:runtime-framework} and the three paragraphs below use the
same organization: (a.1)~Prefill: data view, (a.2)~Prefill: stream loop, and
(b)~Decode with a fixed prompt partition.
Let $B=8{,}192$ and let $\mathcal C_i=[(i-1)B,iB)$ denote the $i$th complete
SGLang prefill chunk ($i\geq1$), distinct from an adaptive interval.
For each layer, $P_i$ contains the partition and summaries of the
completed-root prefix through $\mathcal C_i$; $\mathcal C_{i+1}$ consumes $P_i$.

\noindent\textbf{(a.1) Prefill: data view.}
\label{sec:sparse-prefill}
The historical region in Figure~\ref{fig:runtime-framework}(a.1) uses
$P_{i-1}$ for hierarchical selection.
Each query applies the original $64$-head score in Eq.~\eqref{eq:indexer} to
its interval means. Padding intervals receive $-\infty$; sink intervals
receive $+\infty$. Intervals are consumed in descending score order until
they contribute $C$ historical tokens, clipping the crossing interval to its
required prefix. This fixes the fine-stage work despite variable interval
lengths; clipping is a work-budget policy, not a within-interval ranking.
The current chunk is not summarized: every causally visible current key
receives a dense indexer score, while future keys remain masked.

\noindent\textbf{(a.2) Prefill: stream loop.}
\label{sec:relaxed-partition}
On the main stream, our batched weighted-radix kernel uses interval-length-weighted histograms, breaks ties by interval index, and emits candidate IDs in logical order.
The selected set equals sorting by
$(\text{score descending},\text{interval index ascending})$ and clipping to
$C$ tokens, while avoiding a full per-row sort.

Figure~\ref{fig:runtime-framework}(a.2) instantiates this loop for
SGLang~\citep{zheng2024sglang} chunked prefill.
The first chunk $\mathcal C_1=[0,B)$ uses flat causal DSA scoring because
$P_0$ is absent, then schedules $P_1$.
Chunk $\mathcal C_2=[B,2B)$ reuses $P_1$ for history $[0,B)$ and densely
scores its current causal keys in $[B,2B)$. Here history equals the
$C=8{,}192$ candidate budget, so it admits the entire first chunk;
longer histories are pruned.
In general, selected historical tokens are exactly rescored, while the
unindexed tail and current causal chunk receive dense indexer scores.
Both sets of indexer logits enter one split-row radix Top-$2{,}048$;
MLA then attends to the selected raw tokens. Thus summaries guide historical
candidate selection, while dense-causal scoring admits every visible current
key to Top-$K$ competition without guaranteeing that it is selected.
Immediately after Top-$K$, the main stream launches the side-stream build
of $P_i$ from keys through $\mathcal C_i$, overlapping construction with MLA
and later layers. The next chunk waits on its ready event before using
$P_i$ at the same layer. Thus advancing $i$ makes the newly published
partition the next iteration's $P_{i-1}$.

The side-stream branch reuses historical Key-SSE statistics,
extends them with the current $8{,}192$ keys, and then runs two $\lambda$
rounds without exact repair, two soft Ward rounds, one target-count round,
and a bounded device-only fallback. Static capacities and padding preserve
prefix coverage and $m\leq T$ under CUDA graphs. We evaluate this fixed-shape
approximation separately from the exact-count construction in
Figure~\ref{fig:split-toy}.

For the final prompt chunk, which determines the first generated token,
SCALE uses flat DSA scoring. Each query in that chunk is scored against its
entire causally visible history before Top-$K$ selection.
Appendix~\ref{app:algorithms} and Algorithm~\ref{alg:prefill} give the full
prefill schedule, capacity guarantee, and tensor flow.

\noindent\textbf{(b) Decode with a fixed prompt partition.}
\label{sec:decode}
Figure~\ref{fig:runtime-framework}(b) shows this decode path.
Decode binds the final prompt partition once; each completed block of $64$
generated tokens is appended as one fixed-length summary while the open block
stays exact. Every query scores the prompt and decode summaries, reserves
sink/tail guards, fills the remaining token budget with the same weighted-radix
kernel, and exactly rescans the selected raw tokens before returning
Top-$2{,}048$ IDs to sparse MLA.
Fixed-capacity workspaces and launch sequences keep the path CUDA-graph safe;
Algorithm~\ref{alg:decode} in Appendix~\ref{app:algorithms} gives the
decode step.

{Logical intervals need not align to the physical 64-token
KV pages. The request page table maps candidate positions to physical rows;
splitting and merging modify summaries and metadata without moving KV entries.
A fused decode kernel expands candidates, loads paged index keys, and rescores
them without an intermediate gathered-key buffer.
Appendix~\ref{app:pages} measures page-aligned and unrestricted controls.}

\subsection{Complexity and implementation}
\label{sec:cost}

We count evaluations of the indexer score in
Eq.~\eqref{eq:indexer}, not MLA or measured kernel time.
Let $N$ be the indexed prefix length, $T$ the realized number of summaries,
$C$ the token refinement budget, and $Q$ the number of prefill queries.
Flat DSA scores all $N$ index keys, costing $O(QNDH)$ in prefill and
$O(NDH)$ for one decode query.
\method{} instead scores $T$ summaries and exactly rescores the $C$ admitted
tokens, giving $O(Q(T+C+W)DH)$ in prefill and $O((T+C)DH)$ in decode, where
$W\leq Q+255$ is the exact causal-local window.
{Here $T\leq N/64$ for \method{}-$64$,} while \method{}-$128$ realizes at most
$N/128$ summaries.

Partition construction is separate amortized work.
A full Key-SSE tree costs $O(ND)$, while extending it for $Q$ new tokens
costs $O(QD)$.
Each dynamic-program evaluation and repair is linear in the tree size, and
each Ward round costs $O(M_0D)$.
The implementation reuses existing tree statistics, runs the fixed-shape
split--merge schedule on a side stream, and uses weighted radix selection to
maintain a fixed token budget for variable-length chunks.
Further kernel, workspace, and correctness details are in
Appendix~\ref{app:implementation}.
{Key-SSE itself is not specific to MLA, but the score-error
bound, scoring approximation, and optimized kernels here are instantiated
for DSA. Other indexers require adapted analysis and implementation.}

\section{Experiments}
\label{sec:experiments}

\subsection{Experimental Setup}
\label{sec:protocol}

We evaluate partition fidelity, downstream quality, and the serving cost of
adaptive indexing. {Quality--latency points always use the
same inference configuration.}
{Serving experiments use DeepSeek-V3.2~\citep{deepseekai2025deepseekv32pushingfrontieropen}
in SGLang~\citep{zheng2024sglang} on $8\times$ NVIDIA H200 GPUs with TP8;
operator microbenchmarks use one GPU of the same type.}
Methods with token-level refinement return $K=2{,}048$ tokens from
$C=8{,}192$ candidates.
All hierarchical methods keep the first $64$ sink tokens and the most recent
$256$ tokens exact, process prompts in $8{,}192$-token prefill chunks, and
use CUDA graphs at batch size one. Compared arms share input IDs, weights,
sink/local guards, and precision within each timing experiment.
{Table~\ref{tab:todo-prefill} uses BF16 KV cache.
Figure~\ref{fig:supp-context-scaling} uses FP8 KV cache and medians of three
requests after one warm-up.}
{The expanded sweep uses $131{,}072$ input and $128$ output
tokens with Radix Cache disabled. The sweep contains five measured requests
after two warm-ups. Appendix~\ref{app:expanded-protocol}
details the distinct batches and memory measurements. Accuracy is evaluated
on benchmark prompts, separately from controlled latency workloads.}

\noindent\textbf{Baselines and configurations.}
\textbf{DSA} is the flat trained indexer~\citep{deepseekai2025deepseekv32pushingfrontieropen}.
\textbf{HISA}~\citep{xu2026hisa} scores fixed-block means before token-level
refinement. We denote SCALE by S$x$/M$y$: S$x$ sets a split capacity of
$N/x$ leaves and M$y$ a final capacity of $N/y$ summaries.
These divisors describe nominal average chunk lengths; relaxed counts can
be smaller than their capacities. The main quality comparison uses
\textbf{HISA-128} and \textbf{SCALE-64}, with S8/M64 for SCALE-64.
\textbf{LongCat-HI-style} uses eight-token sub-block summaries and
128-token pages, followed by DSA token refinement.
\textbf{QSA-style direct blocks} selects four-token blocks directly up to
the final token budget, without the intermediate token-refinement stage.
Both are adaptations within the frozen DeepSeek backbone;
Appendix~\ref{app:other-baselines} specifies their implementations.
{SCALE follows the prefill and decode procedure in
Section~\ref{sec:sparse-prefill}. All serving timings use the relaxed constructor.}

\subsection{Downstream quality}
\label{sec:quality}

{We evaluate downstream accuracy on RULER~\citep{hsieh2024ruler}
at 32K and 128K and on LongBench-v2~\citep{bai2025longbench}.
Generation is greedy with shared evaluators; Appendix~\ref{app:longbench-split}
documents the evaluation split. Table~\ref{tab:ruler-128k-all} reports
RULER accuracy by task and model, and Table~\ref{tab:longbench-v2} reports
LongBench-v2 accuracy by context length and difficulty.}

\begin{table*}[t]
\centering
\footnotesize
\setlength{\tabcolsep}{3pt}
\caption{RULER accuracy (\%) by task and model. SCALE-64 uses dense-final; its DeepSeek task scores are from the archived run. Updated aggregates and QSA-style results appear in Appendix~\ref{app:expanded}.}
\label{tab:ruler-128k-all}
\label{tab:ruler-128k}
\resizebox{0.85\linewidth}{!}{%
\begin{tabular}{lrrr>{\columncolor{oursgreen}}r|r>{\columncolor{oursgreen}}r}
\toprule
\multirow{2}{*}{Task} & \multicolumn{4}{c}{DeepSeek-V3.2: RULER 32K+128K} & \multicolumn{2}{|c}{GLM-5-FP8: RULER 128K} \\
\cmidrule(lr){2-5}\cmidrule(lr){6-7}
& DSA & HISA-128 & \shortstack{LongCat-HI-\\style} & \method{}-$64$ & DSA & \method{}-$64$ \\
\midrule
Single-Needle 1 & 100.0 & 100.0 & 100.0 & 100.0 & 100.0 & 100.0 \\
Single-Needle 2 & 96.4 & 64.3 & 60.7 & 96.4 & 100.0 & 100.0 \\
Single-Needle 3 & 100.0 & 64.3 & 67.9 & 100.0 & 100.0 & 100.0 \\
Multi-Key 1 & 89.3 & 46.4 & 50.0 & 82.1 & 100.0 & 100.0 \\
Multi-Key 2 & 100.0 & 21.4 & 25.0 & 100.0 & 100.0 & 92.9 \\
Multi-Key 3 & 100.0 & 28.6 & 32.1 & 100.0 & 100.0 & 85.7 \\
Multi-Value & 89.3 & 49.1 & 54.5 & 75.9 & 100.0 & 89.3 \\
Multi-Query & 92.0 & 58.0 & 62.5 & 81.2 & 100.0 & 100.0 \\
\addlinespace[2pt]
Var. Tracking & 42.1 & 50.7 & 56.4 & 45.7 & 100.0 & 100.0 \\
Common Words & 77.1 & 50.7 & 47.5 & 61.4 & 90.0 & 34.3 \\
Freq. Words & 96.4 & 98.8 & 98.8 & 98.8 & 100.0 & 100.0 \\
SQuAD & 71.4 & 57.1 & 60.7 & 78.6 & 78.6 & 78.6 \\
HotpotQA & 46.4 & 39.3 & 39.3 & 46.4 & 57.1 & 57.1 \\
\midrule
\textbf{Avg.} & \textbf{84.7} & \textbf{56.1} & \textbf{58.1} & \textbf{82.1} & \textbf{94.3} & \textbf{87.5} \\
\bottomrule
\end{tabular}}
\end{table*}

\begin{table*}[t]
\centering
\small
\setlength{\tabcolsep}{6pt}
\caption{LongBench-v2 accuracy (\%) on DeepSeek-V3.2, grouped by context length and difficulty.}
\label{tab:longbench-v2}
\begin{tabular}{lrrrrrrr}
\toprule
Method & \multicolumn{2}{c}{Short} & \multicolumn{2}{c}{Medium} & \multicolumn{2}{c}{Long} & Overall \\
\cmidrule(lr){2-3}\cmidrule(lr){4-5}\cmidrule(lr){6-7}
 & Easy & Hard & Easy & Hard & Easy & Hard & \\
\midrule
DSA & 47.6 & 51.9 & 60.6 & 47.3 & 50.0 & 41.3 & 50.4 \\
HISA-128 & 47.6 & 50.0 & 46.5 & 42.7 & 50.0 & 47.8 & 46.9 \\
LongCat-HI-style & 47.6 & 48.1 & 49.3 & 38.2 & 50.0 & 47.8 & 45.6 \\
QSA-style direct blocks & 47.6 & 49.0 & 53.5 & 45.5 & 53.6 & 43.5 & 48.4 \\
\rowcolor{oursgreen}
\method{}-$64$ & 50.0 & 53.8 & 56.3 & 46.4 & 50.0 & 43.5 & 50.4 \\
\bottomrule
\end{tabular}
\end{table*}

{The task-level SCALE-64 run in Table~\ref{tab:ruler-128k-all}
averages $82.1\%$ on RULER. The updated aggregate evaluation reports
$83.5\%$ RULER accuracy and $50.4\%$
LongBench-v2 accuracy, compared with $56.1\%$ and $46.9\%$ for HISA-128.
SCALE-64 matches flat DSA on LongBench-v2 ($50.4\%$) and is $1.2$ points
below DSA on RULER ($84.7\%$).
LongCat-HI-style achieves $58.1\%$ RULER and $45.6\%$ LongBench-v2.
QSA-style direct blocks achieves $86.5\%$ RULER and $48.4\%$ LongBench-v2,
showing a different trade-off across the two benchmarks.}

As a cross-model quality check on GLM-5-FP8 at 128K, SCALE-64 achieves
$87.5\%$ RULER accuracy; flat DSA scores $94.3\%$.
{This broadens evidence within DSA-based models; we do not
claim measured GLM-5 latency or generalization to arbitrary indexers.}

\subsection{Matched-budget adaptive partitioning}
\label{sec:matched-budget}

\begin{figure*}[t]
\centering
\includegraphics[width=0.8\linewidth]{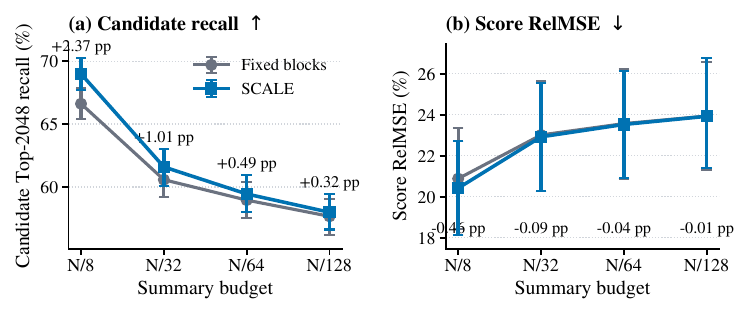}
\caption{Matched-budget 128K RULER replay (624 paired queries). Both methods
admit $8{,}192$ candidates; labels show paired SCALE-minus-fixed changes and
bars show 95\% bootstrap CIs. SCALE starts from an $N/8$ split.}
\label{fig:matched-budget-recall-curve}
\end{figure*}

On the 128K RULER replay, equal-summary comparisons at $N/8$, $N/32$,
$N/64$, and $N/128$ favor SCALE over fixed blocks
(Figure~\ref{fig:matched-budget-recall-curve}): candidate recall increases by
$2.37$, $1.01$, $0.49$, and $0.32$ points at the same $8{,}192$-token budget,
while score RelMSE decreases. {These decode-time retrieval
measurements isolate partition fidelity. The $0.49$-point recall gain at $N/64$ is not
uniform: the high-dispersion quartile gains $1.19$ points and the
low-dispersion quartile loses $0.54$. Appendix~\ref{app:recall-gap} reports
answer-span coverage and task-level limitations.}

We additionally ablate the partition criterion, direct split versus
split--merge, minimum atom size, and $\lambda$-search precision
(Appendix~\ref{app:ablations}). At a matched $N/8$ split, P-key improves
mean Top-$2{,}048$ recall by $1.77$ points over uniform blocks and raises the
fifth percentile from $31.93$ to $35.66$. At $N/64$, over-splitting to $N/8$
then Ward-merging improves on both fixed-64 and direct $N/64$ splitting.

\subsection{End-to-end prefill and decode}
\label{sec:systems}

\begin{figure*}[t]
\centering
\includegraphics[width=\linewidth]{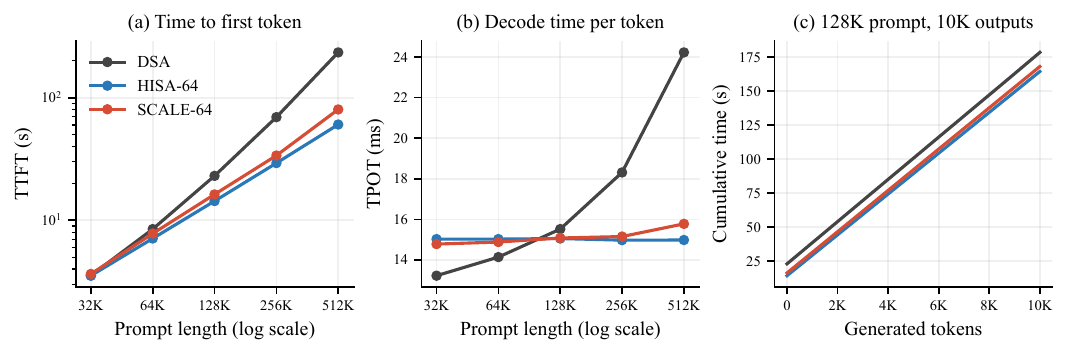}
\caption{{End-to-end context scaling with TP8 and FP8 KV cache.
(a) TTFT versus prompt length (log $y$).
(b) Decode TPOT; (a,b) generate 128 tokens.
(c) Measured cumulative prefill+decode time through 10,000 output tokens
on one 128K prompt. Curves use medians of three requests after one warm-up.
All panels compare DSA, HISA-64, and SCALE-64.}}
\label{fig:supp-context-scaling}
\end{figure*}

{On $128$K input and $128$ output tokens
(Table~\ref{tab:todo-prefill}), SCALE-64 has TTFT
\EteRelaxedSEightTtft{}~s and TPOT \EteRelaxedSEightTpot{}~ms/token,
compared with \EteDsaTtft{}~s and \EteDsaTpot{}~ms/token for DSA.
This configuration achieves $83.5\%$ RULER accuracy. SCALE-128 reduces DSA TTFT to
\EteRelaxedTtft{}~s; HISA-128 has lower TTFT
(\EteHisaOneTwoEightTtft{}~s), while SCALE-128 has lower TPOT.
Figure~\ref{fig:supp-context-scaling} shows measured context scaling;
contexts above the native 160K limit are systems-only.}

\subsection{Finer fixed blocks and richer summaries}
\label{sec:ablations}
\label{sec:expanded}

{We extend both families to nominal granularities of
$128,64,16,8$, and $4$ tokens (Figure~\ref{fig:expanded-granularity};
complete results in Appendix~\ref{app:expanded}). Finer HISA blocks substantially
improve quality. SCALE-16 and HISA-4 achieve similar RULER accuracy
($86.2\%$ versus $86.1\%$), while SCALE-16 has $7.3\%$ lower TTFT
($13.860$ versus $14.946$~s).
SCALE-16 has higher LongBench-v2 accuracy ($51.1\%$ versus $49.4\%$) and
$81.1\%$ less effective summary storage ($47.62$ versus $251.63$~MiB/GPU).
Its sampled peak GPU memory is higher ($130.61$ versus $125.76$~GiB/GPU),
so summary savings do not imply lower total GPU memory.}

\begin{figure*}[t]
\centering
\includegraphics[width=\linewidth]{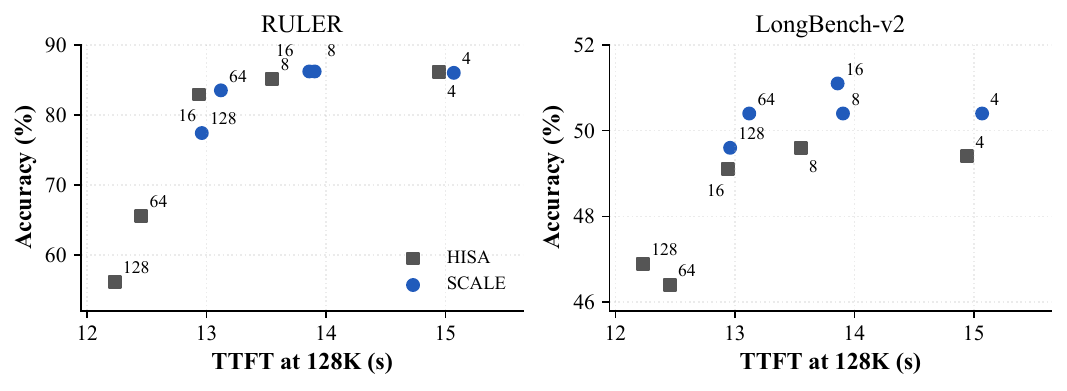}
\caption{{Quality--latency operating points with TP8,
$128$K input and $128$ output tokens. Labels indicate nominal chunk
lengths. Full quality, latency, and memory measurements
appear in Tables~\ref{tab:expanded-granularity}--\ref{tab:expanded-memory}.}}
\label{fig:expanded-granularity}
\end{figure*}

{SCALE-64 and HISA-16 have similar TTFT
($13.120$ versus $12.939$~s, a $1.4\%$ difference). SCALE-64 achieves
higher RULER ($83.5\%$ versus $82.9\%$) and LongBench-v2 accuracy
($50.4\%$ versus $49.1\%$), lower TPOT ($13.855$ versus $14.702$~ms/token),
and $75.1\%$ less effective summary storage ($15.69$ versus $62.91$~MiB/GPU).
We choose S8/M64 as the default: moving from SCALE-128 to SCALE-64 improves
RULER by $6.1$ points for $0.160$~s additional TTFT; moving further to
SCALE-16 gains $2.7$ points for $0.740$~s and increases summary storage
from $15.69$ to $47.62$~MiB/GPU. Fine fixed blocks remain practical,
but reducing HISA's block size from $64$ to $4$ multiplies the summary
count by $16$ and raises TTFT from $12.454$ to $14.946$~s.}

{We also adapt UNIQUE's dispersion correction and QUEST's
per-dimension extrema to fixed chunks in the same DSA refinement pipeline
~\citep{deng2026unique,Tang2024Query}. In the evaluated inference configurations,
standard SCALE-64 achieves $83.5\%$ RULER and $50.4\%$ LongBench-v2,
versus $62.0\%/45.1\%$ for UNIQUE-style and $60.2\%/45.4\%$ for QUEST-style
(Appendix~\ref{app:rich-summaries}). These are evaluated adaptations, not
claims about optimally tuned native systems. Appendix~\ref{app:other-baselines}
also reports a budget-matched LongCat-HI adaptation and a direct four-token
block-selection ablation inspired by QSA.}

\section{Related Work}
\label{sec:related}

\noindent\textbf{Fixed-granularity sparse indexers.}
QSA~\citep{qiu2026designqwen38nextarchitectureevaluation} compresses index
keys into fixed micro-blocks; HISA~\citep{xu2026hisa} and
LongCat-HI~\citep{zan2026longcatsparseattention} score pooled blocks before
token-level refinement.
\method{} keeps this coarse-to-fine interface but allocates the summary
budget non-uniformly according to key-space dispersion.

\noindent\textbf{Adaptive key-space filtering.}
Quest bounds scores with fixed-page extrema, UNIQUE augments fixed-page means
with dispersion, and AB-Sparse varies block sizes across heads
~\citep{Tang2024Query,deng2026unique,liu2026absparse}.
\method{} uses key dispersion to place contiguous boundaries within one
sequence and retains mean-key summaries.

\noindent\textbf{Other sparse-attention systems.}
Static patterns, learned sparse attention, and KV-access methods change
where attention looks or which keys stay resident, rather than adapting
chunk granularity inside a resident index~\citep{child2019generating,beltagy2020longformerlongdocumenttransformer,Jiang2024MInference,yuan2025nativesparseattentionhardwarealigned,lai2026minimaxsparseattention,fu2026sparda,ribar2024sparq,sun2025shadowkv,liu2025retrievalattention,qi2026pariskv,zhao2026spin,yang2026selfindexing}.

\section{Conclusion}
\label{sec:conclusion}

We introduce \method{}, a training-free adaptive-resolution hierarchical index
that allocates a fixed summary budget according to query-independent key
dispersion, using finer resolution for heterogeneous regions and coarser
resolution for homogeneous ones.
At matched summary and refinement budgets, \method{} improves candidate recall
over fixed-block indexing by $0.32$--$2.37$ percentage points.
{At the nominal $N/64$ operating point,} \method{}-$64$ raises pooled RULER accuracy from
{$65.6$ to $83.5$} over HISA-64, achieves the same LongBench-v2 point estimate
as DSA ($50.4$), and reduces DSA TTFT from
\EteDsaTtft{} to \EteRelaxedSEightTtft{} seconds.
{The finer-granularity sweep shows favorable summary-storage trade-offs
at comparable quality and latency. We report total peak GPU memory
separately from summary storage.}

\label{sec:main-end}

\begingroup\small
\setlength{\parskip}{0pt}
\titlespacing*{\section}{0pt}{1ex plus 0.2ex}{0.4ex}
\section*{Acknowledgements}
This work was supported by the EU Horizon project DataGEMS (101188416);
by the $\mathrm{\Upsilon\Pi AI\Theta A}$ \& NextGenerationEU project HARSH
($\mathrm{\Upsilon\Pi 3TA}$-0560901), carried out within the framework of
the National Recovery and Resilience Plan ``Greece 2.0'' with funding from
the European Union--NextGenerationEU; and by the National Natural Science
Foundation of China (62202450).
This work was granted access to the HPC resources of IDRIS under allocation
2025-A0191012641 made by GENCI.

\section*{AI Use Statement}
We used generative AI tools to assist with drafting and language editing of
the manuscript, including grammar, wording, paragraph flow, and the clarity
of technical descriptions, and with \LaTeX{} formatting and figure/table
layout.
All AI-assisted outputs were reviewed and verified by the authors.
The authors take full responsibility for the methodology, implementation,
mathematical claims, experimental results, and final content of the
manuscript.

\begin{samepage}
\section*{Reproducibility Statement}
Code and reproduction instructions are available on the
\href{https://github.com/amy-77/Scale}{project page}.
Appendices~\ref{app:algorithms}--\ref{app:implementation},
\ref{app:serving}, and~\ref{app:protocol} provide algorithms, proofs,
configurations, and evaluation protocols;
Appendices~\ref{app:expanded}--\ref{app:pages} cover additional
comparisons and cache controls.
\par\end{samepage}
\par\endgroup

\clearpage
\bibliography{biblio}

\begin{thebibliography}{27}
\providecommand{\natexlab}[1]{#1}
\providecommand{\url}[1]{\texttt{#1}}
\expandafter\ifx\csname urlstyle\endcsname\relax
  \providecommand{\doi}[1]{doi: #1}\else
  \providecommand{\doi}{doi: \begingroup \urlstyle{rm}\Url}\fi

\bibitem[Bai et~al.(2025)Bai, Tu, Zhang, Peng, Wang, Lv, Cao, Xu, Hou, Dong,
  et~al.]{bai2025longbench}
Yushi Bai, Shangqing Tu, Jiajie Zhang, Hao Peng, Xiaozhi Wang, Xin Lv, Shulin
  Cao, Jiazheng Xu, Lei Hou, Yuxiao Dong, et~al.
\newblock {LongBench v2}: Towards deeper understanding and reasoning on
  realistic long-context multitasks.
\newblock In \emph{Proceedings of the 63rd Annual Meeting of the Association
  for Computational Linguistics (Volume 1: Long Papers)}, pages 3639--3664,
  2025.

\bibitem[Beltagy et~al.(2020)Beltagy, Peters, and
  Cohan]{beltagy2020longformerlongdocumenttransformer}
Iz~Beltagy, Matthew~E Peters, and Arman Cohan.
\newblock {Longformer}: The long-document transformer.
\newblock \emph{arXiv preprint arXiv:2004.05150}, 2020.

\bibitem[Child et~al.(2019)Child, Gray, Radford, and
  Sutskever]{child2019generating}
Rewon Child, Scott Gray, Alec Radford, and Ilya Sutskever.
\newblock Generating long sequences with sparse transformers.
\newblock \emph{arXiv preprint arXiv:1904.10509}, 2019.

\bibitem[{DeepSeek-AI}(2024)]{deepseekai2024deepseekv2}
{DeepSeek-AI}.
\newblock {DeepSeek-V2}: A strong, economical, and efficient mixture-of-experts
  language model.
\newblock \emph{arXiv preprint arXiv:2405.04434}, 2024.
\newblock URL \url{https://arxiv.org/abs/2405.04434}.

\bibitem[Deng et~al.(2026)Deng, Ling, Fan, and Li]{deng2026unique}
Keqi Deng, Shaoshi Ling, Ruchao Fan, and Jinyu Li.
\newblock {UNIQUE}: Universal top-k sparse attention for training-free
  inference and sparsity-aware training.
\newblock \emph{arXiv preprint arXiv:2605.27740}, 2026.

\bibitem[Fu et~al.(2026)Fu, Xiao, Dong, Han, and Villa]{fu2026sparda}
Yaosheng Fu, Guangxuan Xiao, Xin Dong, Song Han, and Oreste Villa.
\newblock {SparDA}: Sparse decoupled attention for efficient long-context {LLM}
  inference.
\newblock \emph{arXiv preprint arXiv:2606.04511}, 2026.

\bibitem[{GLM-5-Team}(2026)]{glm5team2026glm5}
{GLM-5-Team}.
\newblock {GLM-5}: from vibe coding to agentic engineering.
\newblock \emph{arXiv preprint arXiv:2602.15763}, 2026.
\newblock URL \url{https://arxiv.org/abs/2602.15763}.

\bibitem[Hsieh et~al.(2024)Hsieh, Sun, Kriman, Acharya, Rekesh, Jia, and
  Ginsburg]{hsieh2024ruler}
Cheng-Ping Hsieh, Simeng Sun, Samuel Kriman, Shantanu Acharya, Dima Rekesh, Fei
  Jia, and Boris Ginsburg.
\newblock {RULER}: What{\textquoteright}s the real context size of your
  long-context language models?
\newblock In \emph{First Conference on Language Modeling}, 2024.
\newblock URL \url{https://openreview.net/forum?id=kIoBbc76Sy}.

\bibitem[Jiang et~al.(2024)Jiang, Li, Zhang, Wu, Luo, Ahn, Han, Abdi, Li, Lin,
  Yang, and Qiu]{Jiang2024MInference}
Huiqiang Jiang, Yucheng Li, Chengruidong Zhang, Qianhui Wu, Xufang Luo, Surin
  Ahn, Zhenhua Han, Amir~H. Abdi, Dongsheng Li, Chin{-}Yew Lin, Yuqing Yang,
  and Lili Qiu.
\newblock {MInference} 1.0: Accelerating pre-filling for long-context {LLM}s
  via dynamic sparse attention.
\newblock In Amir Globersons, Lester Mackey, Danielle Belgrave, Angela Fan,
  Ulrich Paquet, Jakub~M. Tomczak, and Cheng Zhang, editors, \emph{Advances in
  Neural Information Processing Systems}, volume~37, pages 52481--52515, 2024.
\newblock URL
  \url{https://proceedings.neurips.cc/paper_files/paper/2024/hash/5dfbe6f5671e82c76841ba687a8a9ecb-Abstract-Conference.html}.

\bibitem[{Kimi Team}(2025)]{kimiteam2025kimik2}
{Kimi Team}.
\newblock {Kimi K2}: Open agentic intelligence.
\newblock \emph{arXiv preprint arXiv:2507.20534}, 2025.
\newblock URL \url{https://arxiv.org/abs/2507.20534}.

\bibitem[Lai et~al.(2026)Lai, Xu, Yang, Chen, Xu, Zeng, Li, Sun, Zhu, Zhang,
  et~al.]{lai2026minimaxsparseattention}
Xunhao Lai, Weiqi Xu, Yufeng Yang, Qiaorui Chen, Yang Xu, Lunbin Zeng, Xiaolong
  Li, Haohai Sun, Haichao Zhu, Vito Zhang, et~al.
\newblock {MiniMax} sparse attention.
\newblock \emph{arXiv preprint arXiv:2606.13392}, 2026.

\bibitem[Liu et~al.(2024)Liu, Feng, Xue, Wang, Wu, Lu, Zhao, Deng, Zhang, Ruan,
  et~al.]{deepseekai2025deepseekv3technicalreport}
Aixin Liu, Bei Feng, Bing Xue, Bingxuan Wang, Bochao Wu, Chengda Lu, Chenggang
  Zhao, Chengqi Deng, Chenyu Zhang, Chong Ruan, et~al.
\newblock {DeepSeek-V3} technical report.
\newblock \emph{arXiv preprint arXiv:2412.19437}, 2024.

\bibitem[Liu et~al.(2025)Liu, Mei, Lin, Xue, Wang, Xu, Wu, Zhang, Lin, Dong,
  et~al.]{deepseekai2025deepseekv32pushingfrontieropen}
Aixin Liu, Aoxue Mei, Bangcai Lin, Bing Xue, Bingxuan Wang, Bingzheng Xu,
  Bochao Wu, Bowei Zhang, Chaofan Lin, Chen Dong, et~al.
\newblock {DeepSeek-V3.2}: Pushing the frontier of open large language models.
\newblock \emph{arXiv preprint arXiv:2512.02556}, 2025.

\bibitem[Liu et~al.(2026{\natexlab{a}})Liu, Chen, Lu, Jiang, Han, Zhang, Chen,
  Zhang, Ding, Zhang, et~al.]{liu2025retrievalattention}
Di~Liu, Meng Chen, Baotong Lu, Huiqiang Jiang, Zhenhua Han, Qianxi Zhang,
  Qi~Chen, Chengruidong Zhang, Bailu Ding, Kai Zhang, et~al.
\newblock {RetrievalAttention}: Accelerating long-context {LLM} inference via
  vector retrieval.
\newblock \emph{Advances in Neural Information Processing Systems},
  38:\penalty0 54358--54385, 2026{\natexlab{a}}.

\bibitem[Liu et~al.(2026{\natexlab{b}})Liu, Wang, Chen, Gong, Yuan, Zhao, Feng,
  Chen, and Guo]{liu2026absparse}
Di~Liu, Ruitian Wang, Chen Chen, Mingliang Gong, Yongjie Yuan, Han Zhao,
  Yu~Feng, Quan Chen, and Minyi Guo.
\newblock {AB-Sparse}: Sparse attention with adaptive block size for accurate
  and efficient long-context inference.
\newblock \emph{arXiv preprint arXiv:2605.12110}, 2026{\natexlab{b}}.

\bibitem[Qi et~al.(2026)Qi, Chen, Jiang, Wang, Peng, and
  Palpanas]{qi2026pariskv}
Yanlin Qi, Xinhang Chen, Huiqiang Jiang, Qitong Wang, Botao Peng, and Themis
  Palpanas.
\newblock {ParisKV}: Fast and drift-robust {KV}-cache retrieval for
  long-context {LLM}s.
\newblock In \emph{Forty-third International Conference on Machine Learning},
  2026.
\newblock URL \url{https://openreview.net/forum?id=wxD4wTYQXt}.

\bibitem[Qiu et~al.(2026)Qiu, Wang, Li, Li, Xu, Wang, Zhang, Men, Mao, Zhang,
  et~al.]{qiu2026designqwen38nextarchitectureevaluation}
Zihan Qiu, Zekun Wang, Xiao Li, Yanpeng Li, Yang Xu, Yixuan Wang, Huaqing
  Zhang, Rui Men, Bochao Mao, Chengruidong Zhang, et~al.
\newblock On the design of {Qwen3.8-Next} architecture: Evaluation, efficiency,
  and training stability.
\newblock \emph{arXiv preprint arXiv:2608.30320}, 2026.

\bibitem[Ribar et~al.(2024)Ribar, Chelombiev, Hudlass-Galley, Blake, Luschi,
  and Orr]{ribar2024sparq}
Luka Ribar, Ivan Chelombiev, Luke Hudlass-Galley, Charlie Blake, Carlo Luschi,
  and Douglas Orr.
\newblock Sparq attention: bandwidth-efficient llm inference.
\newblock In \emph{Proceedings of the 41st International Conference on Machine
  Learning}, ICML'24. JMLR.org, 2024.

\bibitem[Sun et~al.(2025)Sun, Chang, Bao, Zheng, Zheng, Liu, Dong, Chi, and
  Chen]{sun2025shadowkv}
Hanshi Sun, Li-Wen Chang, Wenlei Bao, Size Zheng, Ningxin Zheng, Xin Liu, Harry
  Dong, Yuejie Chi, and Beidi Chen.
\newblock Shadowkv: Kv cache in shadows for high-throughput long-context llm
  inference.
\newblock In \emph{Proceedings of the 42nd International Conference on Machine
  Learning}, ICML'25. JMLR.org, 2025.

\bibitem[Tang et~al.(2024)Tang, Zhao, Zhu, Xiao, Kasikci, and
  Han]{Tang2024Query}
Jiaming Tang, Yilong Zhao, Kan Zhu, Guangxuan Xiao, Baris Kasikci, and Song
  Han.
\newblock {QUEST}: Query-aware sparsity for efficient long-context {LLM}
  inference.
\newblock In \emph{Forty-first International Conference on Machine Learning},
  2024.
\newblock URL \url{https://openreview.net/forum?id=KzACYw0MTV}.

\bibitem[Ward~Jr(1963)]{ward1963hierarchical}
Joe~H Ward~Jr.
\newblock Hierarchical grouping to optimize an objective function.
\newblock \emph{Journal of the American statistical association}, 58\penalty0
  (301):\penalty0 236--244, 1963.

\bibitem[Xu et~al.(2026)Xu, Meng, Jiang, Wang, Zhou, Wang, Wu, Pan, Tang, Pei,
  Liu, di~yin, Sun, and Zhang]{xu2026hisa}
Yufei Xu, Fanxu Meng, Fan Jiang, Yuxuan Wang, Ruijie Zhou, Zhaohui Wang, Jiexi
  Wu, Zhixin Pan, Xiaojuan Tang, Wenjie Pei, Tongxuan Liu, di~yin, Xing Sun,
  and Muhan Zhang.
\newblock {HISA}: Efficient hierarchical indexing for fine-grained sparse
  attention.
\newblock In \emph{Third Conference on Language Modeling}, 2026.
\newblock URL \url{https://openreview.net/forum?id=GnWqiwzNzK}.

\bibitem[Yang et~al.(2026)Yang, Zhang, Zhao, Chen, and
  Tang]{yang2026selfindexing}
Xu~Yang, Jiapeng Zhang, Dongyang Zhao, Guo Chen, and Zhuo Tang.
\newblock Self-indexing kvcache: Predicting sparse attention from compressed
  keys.
\newblock In \emph{Proceedings of the AAAI Conference on Artificial
  Intelligence}, volume~40, pages 27675--27683, 2026.

\bibitem[Yuan et~al.(2025)Yuan, Gao, Dai, Luo, Zhao, Zhang, Xie, Wei, Wang,
  Xiao, et~al.]{yuan2025nativesparseattentionhardwarealigned}
Jingyang Yuan, Huazuo Gao, Damai Dai, Junyu Luo, Liang Zhao, Zhengyan Zhang,
  Zhenda Xie, Yuxing Wei, Lean Wang, Zhiping Xiao, et~al.
\newblock Native sparse attention: Hardware-aligned and natively trainable
  sparse attention.
\newblock In \emph{Proceedings of the 63rd Annual Meeting of the Association
  for Computational Linguistics (Volume 1: Long Papers)}, pages 23078--23097,
  2025.

\bibitem[Zan et~al.(2026)Zan, Zhang, Tan, Liu, Wang, Li, Ma, Wu, Lu, Li,
  et~al.]{zan2026longcatsparseattention}
Wen Zan, Jiaqi Zhang, Jianchao Tan, Hong Liu, Cunguang Wang, Xiang Li, Duyue
  Ma, Guanyu Wu, Yifan Lu, Fengcun Li, et~al.
\newblock Longcat sparse attention: Taming the lightning via streaming-aware
  hierarchical cross-layer indexing.
\newblock \emph{arXiv preprint arXiv:2608.01662}, 2026.

\bibitem[Zhao et~al.(2026)Zhao, Lu, Lin, Chen, Liu, Zhang, Miao, Yang, Shen,
  Chen, et~al.]{zhao2026spin}
Zihan Zhao, Baotong Lu, Shengjie Lin, Yizou Chen, Jing Liu, Yanqi Zhang, Ziming
  Miao, Ming-Chang Yang, Haiying Shen, Qi~Chen, et~al.
\newblock Unifying sparse attention with hierarchical memory for scalable
  long-context llm serving.
\newblock \emph{arXiv preprint arXiv:2604.26837}, 2026.

\bibitem[Zheng et~al.(2024)Zheng, Yin, Xie, Sun, Huang, Yu, Cao, Kozyrakis,
  Stoica, Gonzalez, et~al.]{zheng2024sglang}
Lianmin Zheng, Liangsheng Yin, Zhiqiang Xie, Chuyue Sun, Jeff Huang, Cody~H Yu,
  Shiyi Cao, Christos Kozyrakis, Ion Stoica, Joseph~E Gonzalez, et~al.
\newblock {SGLang}: Efficient execution of structured language model programs.
\newblock \emph{Advances in neural information processing systems},
  37:\penalty0 62557--62583, 2024.

\end{thebibliography}
\bibliographystyle{plainnat}

\clearpage
\onecolumn
\appendix
\section*{Appendix}
\section{Algorithmic and serving details}
\label{app:algorithms}

\textbf{Toy split--merge example.}
Figure~\ref{fig:split-toy} uses the scalar keys
$z=[0,0.5]^{\times6}\Vert[3,3.5]^{\times2}$.
The displayed Key-SSE values are $E_K([1,16])=28$,
$E_K([1,8])=0.50$, $E_K([9,16])=18.50$, and
$E_K([9,12])=E_K([13,16])=0.25$.
At $\lambda=0.125$, the two children of $[9,16]$ each cost
$F_c=0.25+0.125=0.375$, so splitting costs $0.750$, less than keeping
the parent at $18.625$. Its direct split gain is
$18.50-0.25-0.25=18>\lambda$.
For $[1,8]$, the possible children $[1,4]$ and $[5,8]$ also each have
$E_K=0.25$ and $F_c=0.375$, but keeping costs only
$0.50+0.125=0.625<0.750$. Its direct gain is zero, so it stays intact.
At the root, splitting costs $0.625+0.750=1.375<28.125$.
The resulting lengths $(8,4,4)$ meet the toy budget $M_0=3$.
For merge target $T=2$, the adjacent Ward costs are $0$ and $18$;
removing the first boundary produces $[1,12]$ and $[13,16]$.
Cell colors use $\tilde z_t=z_t/3.5$ and the same bins
as Figure~\ref{fig:overview}; splitting and merging never change a token's
color. Key-SSE, $\lambda$, and Ward costs are computed from the unscaled
$z_t$, so the numerical example retains a single consistent cost scale.

\textbf{Searching the leaf penalty.}
The upper flow in Figure~\ref{fig:split-toy}(a) maintains
an infeasible lower endpoint $\lambda_{\mathrm{lo}}$ and a feasible upper
endpoint $\lambda_{\mathrm{hi}}$. With $\mathcal R$ the set of tree roots,
initialize $\lambda_{\mathrm{lo}}=0$ and
$\lambda_{\mathrm{hi}}=2\max_{r\in\mathcal R}E_K(r)+1$.
The upper endpoint exceeds every possible split gain, leaving one interval
per root; it is feasible for the configured budgets $M_0\geq|\mathcal R|$.
If the count at zero is already feasible, use $\lambda=0$ directly.

Otherwise, each round evaluates the $16$ interior candidates
\[
\lambda_j=\lambda_{\mathrm{lo}}+
\frac{j}{17}(\lambda_{\mathrm{hi}}-\lambda_{\mathrm{lo}}),
\qquad j=1,\ldots,16.
\]
GPU programs evaluate Eq.~\eqref{eq:dp} bottom-up in parallel over roots
and candidate groups, reducing root counts to one $m(\lambda_j)$ per
candidate. A device-side update retains the adjacent grid points around
the first feasible count $m(\lambda_j)\leq M_0$, including the old endpoints
when needed. Thus each active round shrinks the bracket by $17\times$.
The exact path uses at most six rounds, with early stopping when the feasible
endpoint's deficit is at most $0.05\%$ of $M_0$; later captured launches
return immediately without host synchronization.
It selects the feasible endpoint and repairs any remaining deficit by
repeatedly adding the available split with the largest Key-SSE reduction
until exactly $M_0$ leaves are present. The GPU radix implementation
reproduces this greedy order. ``Exact'' refers to the leaf count, not to a
globally optimal solution of the count-constrained partition problem.

\begingroup
\subsection{Penalized objective and fixed-budget certificate}
\label{app:optimality}

Let $\mathcal D$ be the admissible partitions of the dyadic forest, and
$E(P)=\sum_{b\in P}E_K(b)$. The desired splitting problem is
$E^*_{M_0}=\min_{P\in\mathcal D,\,|P|=M_0}E(P)$.
The penalty $\lambda$ charges for each additional interval, giving
\[
F(\lambda)=\min_{P\in\mathcal D}\{E(P)+\lambda|P|\}.
\]
Every admissible subtree partition either keeps its root or partitions
both children. By induction from the leaves, Eq.~\eqref{eq:dp} evaluates
both possibilities with optimal subtree costs and hence exactly minimizes
this penalized objective for each fixed $\lambda$. Summing root optima
solves the forest problem. The interval count is non-increasing in
$\lambda$ with the specified deterministic tie rule, but some counts may
be skipped; searching $\lambda$ alone does not always attain $M_0$.

For every fixed-$M_0$ feasible partition, penalized optimality gives
$F(\lambda)\leq E(P)+\lambda M_0$. Consequently,
\begin{equation}
\label{eq:budget-certificate}
L_{M_0}(\lambda):=F(\lambda)-\lambda M_0
\;\leq\; E^*_{M_0}\;\leq\;
U_{M_0}:=E(\widehat P),
\end{equation}
where $\widehat P$ is the feasible partition after exact-count repair.
Thus $0\leq U_{M_0}-E^*_{M_0}\leq U_{M_0}-L_{M_0}(\lambda)$ is a
computable additive suboptimality certificate. If the DP emits $m\leq M_0$
intervals and repair reduces Key-SSE by $R$, its gap is
\[
U_{M_0}-L_{M_0}(\lambda)=\lambda(M_0-m)-R.
\]
When $m=M_0$, no repair is needed and the gap is zero: the DP partition
is globally optimal for the fixed-$M_0$ problem within $\mathcal D$.
For Figure~\ref{fig:split-toy}, $F(0.125)=1.375$, so
$L_3=1.375-0.125\times3=1.0$, equal to the constructed partition's Key-SSE.
When repair is needed, it reaches the target count but need not preserve
fixed-budget global optimality. Adjacent Ward merging is also greedy;
this splitting-stage certificate does not certify its final $T$-interval
partition. The bounded serving schedule guarantees coverage and at most
$T$ summaries, not exact count or global Key-SSE optimality.
\endgroup

\begin{algorithm}[t]
\caption{SCALE exact-count partition construction.}
\label{alg:partition}
\begin{algorithmic}[1]
\REQUIRE FP8 keys/scales $(K,s)$; indexed length $N$; split target $M_0$;
merge target $T$
\STATE Build or extend the dyadic Key-SSE forest
\STATE Fixed-budget Key-SSE split: search $\lambda$ with
parallel dynamic-program evaluations
\STATE Materialize the feasible leaf mask and split gains
\STATE Exact-count repair: radix-select gains and reach
$M_0$ leaves
\STATE Emit intervals and their key sums and means
\WHILE{leaf count $m>T$}
  \STATE Target-count Ward merge: compute costs and select
  eligible cheap edges
  \STATE Form a deterministic non-overlapping matching
  \STATE Merge without overshooting $T$; compact intervals, sums, and means
\ENDWHILE
\STATE Requantize interval means to FP8 summaries
\end{algorithmic}
\end{algorithm}

\textbf{Relaxed fixed-shape schedule.}
The serving path uses two $\lambda$ rounds and materializes
$m_{\mathrm{split}}\leq M_0$ leaves without exact repair. Two soft rounds merge
non-overlapping pairs satisfying
$\Delta_K(a,b)<2\lambda$, followed by one target-count round. If that matching
cannot fit the output capacity, at most
$\lceil\log_2\lceil M_0/T\rceil\rceil$ fixed pairing rounds merge only while
$m>T$. Thus the schedule guarantees $m\leq T$ without host synchronization.
Arrays have static capacity $64\lceil T/64\rceil$; rows beyond the device-side
logical count are normalized to $(N,0)$ and ignored.

Algorithm~\ref{alg:prefill} is the chunked-prefill loop of
Figure~\ref{fig:runtime-framework}(a.1--a.2).
Algorithm~\ref{alg:decode} is one decode step with a fixed prompt partition.

\begin{algorithm}[t]
\caption{Sparse prefill for query chunk $\mathcal C_i$ ($i\geq1$).}
\label{alg:prefill}
\begin{algorithmic}[1]
\REQUIRE queries $Q_i$ in $\mathcal C_i$; raw keys; previous partition $P_{i-1}$; budget $C$
\IF{$P_{i-1}$ is unavailable, too short, or $i$ is the final prompt chunk}
  \STATE Compute flat DSA logits and their Top-$K$ IDs
\ELSE
  \STATE Wait for $P_{i-1}$'s ready event
  \STATE Score summaries and weighted-radix select $C$ historical tokens
  \STATE Exactly score selected history and densely score the causal local window
  \STATE Apply split-row radix Top-$K$
\ENDIF
\STATE Launch the side-stream build of $P_i$ and record its ready event
\RETURN request-relative Top-$K$ token IDs
\end{algorithmic}
\end{algorithm}

\begin{algorithm}[t]
\caption{One \method{} decode step.}
\label{alg:decode}
\begin{algorithmic}[1]
\REQUIRE query $q$; prompt partition $P$; generated length $n$; budget $C$
\IF{a $64$-token generated block has completed}
  \STATE Mean-pool, requantize, and append its interval summary
\ENDIF
\STATE Score summaries and reserve exact sink/tail tokens
\STATE Weighted-radix fill the remaining budget with clipped intervals
\STATE Exactly score the $C$ raw candidates and return their Top-$K$ IDs
\end{algorithmic}
\end{algorithm}

\section{Proof of the Key-SSE score bound}
\label{app:key-sse-proof}

\begin{proof}[Proof of Proposition~\ref{prop:key-sse-score}]
For every token $t$ in chunk $b$, ReLU's $1$-Lipschitz property, the triangle
inequality, and Cauchy--Schwarz give
\[
\left|I(i,t)-I(i,\mu_b)\right|
\leq \sum_{h=1}^{H}|w_{i,h}|
 \left|q_{i,h}^{\top}(k_t-\mu_b)\right|
\leq A_i\lVert k_t-\mu_b\rVert_2 .
\]
Squaring and averaging this inequality over $t\in b$ gives
Eq.~\eqref{eq:score-bound-rms}. Summing its squared form over all chunks in
$P$ and dividing by $N$ gives Eq.~\eqref{eq:score-bound-global}.
\end{proof}

\paragraph{Requantized summaries.}
Proposition~\ref{prop:key-sse-score} uses the dequantized mean $\mu_b$.
The implementation stores a requantized mean $\widehat{\mu}_b$.
Applying the same Lipschitz argument and the RMS triangle inequality gives
\[
\left(\frac{1}{|b|}\sum_{t\in b}
 \left|I(i,t)-I(i,\widehat{\mu}_b)\right|^2\right)^{1/2}
\leq A_i\left(
\sqrt{\frac{E_K(b)}{|b|}}+
\lVert\mu_b-\widehat{\mu}_b\rVert_2
\right).
\]
The second term is the error introduced by quantizing the summary and is
separate from the Key-SSE partition objective.

\section{Partition invariants and implementation details}
\label{app:implementation}

\textbf{Coverage.}
The indexed prefix length is
$N_{\mathrm{indexed}}=\lfloor N/256\rfloor\cdot256$.
Emitted intervals are sorted, non-overlapping, atom-aligned, and cover
$[0,N_{\mathrm{indexed}})$ exactly.
Padding rows have zero length and never participate in selection.
The suffix $[N_{\mathrm{indexed}},N)$ remains in the exact local region.

\textbf{Rules for equal values.}
When the keep and split costs are equal, the dynamic program
keeps the parent unsplit.
Repair orders equal gains lexicographically by token start, tree level, and
node index.
Weighted selection orders equal summary scores by interval index.
The optimized radix paths are tested against these reference orders.
Final Top-$K$ comparison is set-based because equal FP8 logits may be resolved
by GPU atomics in different orders.

\textbf{Target merge.}
Suppose a round begins with $m$ leaves and target $T$.
The implementation admits the $2(m-T)$ cheapest adjacent edges before
non-overlap filtering.
It then selects at most $m-T$ matched pairs, so a round cannot overshoot the
target.
Rows are compacted together with interval sums and means; no key rescan is
required for summaries.
If a fixed round cap cannot reach $T$, that configuration is reported as
incomplete.
The relaxed variant instead follows its soft and target-count rounds with the
fixed-capacity fallback in Section~\ref{sec:relaxed-partition}; its valid-row
count may be below $T$, but it always fits the exported capacity.

\paragraph{FP8 summaries.}
Raw index keys use E4M3 values with one FP32 scale per token.
Tree accumulation and Ward statistics use FP64 in the reference-compatible
path.
After merging, the interval total is divided by its length and requantized to
one E4M3 vector plus one scale.
Summary pages reuse the index-key page layout with $64$ rows per page.

\section{Detailed operator tables}
\label{app:operator-tables}

{Section~\ref{sec:protocol} validates each optimized operator against a
functional reference. The two tables below report kernel times on one GPU,
using CUDA-event medians after warm-up.

Table~\ref{tab:operator-partition} measures partition construction.
Incremental Key-SSE tree extension for an added $8$K chunk takes
$0.082$--$0.083$~ms from $16$K to $128$K.
At $128$K, a full raw-FP8 rebuild takes $0.282$~ms,
and the PyTorch materialized rebuild takes $1.307$~ms.
The fused split is $7.71\times$ faster,
and Triton+radix Ward merge is $3.70\times$ faster.
These construction kernels remain milliseconds, below the seconds of TTFT
in Table~\ref{tab:todo-prefill}.

Table~\ref{tab:operator-selector} reports hierarchical selection at the
$128$K production shape. Prefill leaf selection is
$4.00\times$ faster, decode weighted selection is
$2.17\times$ faster, and fine candidate scoring is
$1.42\times$ faster. Fine scoring retains exact
token-level rescoring of the $C{=}8{,}192$ admitted tokens.}

\begin{table}[t]
\centering
\small
\caption{{Partition-construction operator latency (ms, median of 10 post-warm-up CUDA-event samples). All optimized split/merge boundaries match the PyTorch reference; incremental tree reuse is bitwise equal to a full raw-FP8 build.}}
\label{tab:operator-partition}
\resizebox{0.9\linewidth}{!}{%
\begin{tabular}{llrrrrr}
\toprule
Stage & Implementation & 8K & 16K & 32K & 64K & 128K \\
\midrule
Key-SSE tree & PyTorch materialized & {0.456} & {0.453} & {0.448} & {0.735} & {1.307} \\
Key-SSE tree & Raw-FP8 Triton & {0.065} & {0.075} & {0.104} & {0.165} & {0.282} \\
Key-SSE tree & Incremental Triton ($+8$K) & {0.062} & {0.082} & {0.083} & {0.082} & {0.082} \\
Split & PyTorch dynamic program+sort & {7.862} & {7.879} & {7.881} & {7.934} & {7.890} \\
Split & Fused dynamic program+radix & {0.977} & {1.041} & {1.024} & {1.010} & {1.024} \\
Target merge & PyTorch sort+compact & {8.131} & {8.160} & {8.116} & {9.083} & {8.996} \\
Target merge & Triton+radix & {2.407} & {2.470} & {2.442} & {2.501} & {2.432} \\
\bottomrule
\end{tabular}}
\end{table}

\begin{table}[t]
\centering
\small
\caption{{Hierarchical-selection operators at the $128$K production shape (median CUDA-event time). Fine scoring and split Top-$K$ use the deployed optimized kernels.}}
\label{tab:operator-selector}
\resizebox{0.75\linewidth}{!}{%
\begin{tabular}{llrrr}
\toprule
Operator & Unit & Baseline & Optimized & Speedup \\
\midrule
Prefill leaf selection & ms & {1.232} & {0.308} & {4.00$\times$} \\
Fine candidate scoring & ms & {2.929} & {2.062} & {1.42$\times$} \\
Top-$K$ over leaf+local & ms & {1.344} & {0.752} & {1.79$\times$} \\
Decode weighted selection & $\mu$s & {29.054} & {13.372} & {2.17$\times$} \\
\bottomrule
\end{tabular}}
\end{table}

\section{Serving configuration}
\label{app:serving}

The primary configuration uses atom $1$, $256$-token roots,
an $N/8$ split budget, an $N/64$ final summary budget, at most eight captured
merge rounds, up to six $\lambda$ rounds with $16$ interior candidates each,
candidate budget $8{,}192$,
sink $64$, local tail $256$, and decode indexing chunk $64$.
All $61$ DeepSeek-V3.2 indexer layers use the same configuration.
Partition construction uses a side CUDA stream and CUDA graph replay where
the shape has already been captured.

The \method{}-$128$ arm uses an $N/32$ split budget and an
$N/128$ final summary budget; \method{}-$64$ uses $N/8$ and $N/64$,
respectively.
Both use two $16$-candidate $\lambda$ steps, no exact repair, two soft merge
rounds at $\alpha=2$, one target-count Ward round, and two deterministic
capacity-fallback rounds.

\textbf{Chunked prefill timeline.}
Figure~\ref{fig:runtime-framework}(a.1--a.2) uses one-based chunk indices:
$\mathcal C_i=[(i-1)B,iB)$ for a complete $B=8{,}192$-token server chunk.
At each layer, $\mathcal C_1$ uses flat DSA because $P_0$ is absent.
After its Top-$K$, a side stream builds $P_1$ over $[0,B)$ while the main
stream continues MLA and later layers.
Chunk $\mathcal C_2$ waits for and consumes $P_1$; its history equals the
$8{,}192$-token candidate budget, so this step performs no prefix pruning.
The current causal window $[B,2B)$ is still scored densely by the indexer.
After Top-$K$, construction extends the root forest and repartitions
$[0,2B)$ into $P_2$ for $\mathcal C_3$.
Historical tree statistics are reused; the next partition covers the entire
completed-root prefix, including the just-processed chunk.
SCALE uses flat DSA scoring for the last prompt chunk and
still constructs the final partition for decode.
Decode binds that completed prompt partition once.

\textbf{Tree reuse.}
The dyadic forest never crosses a $256$-token root.
When a prompt chunk adds new complete roots, all existing node energies are
copied into their new level offsets and kernels are launched only for new
roots.
The subsequent $\lambda$ search, repair, and merge still process the full
forest because their budgets and boundaries can change globally.

\textbf{Claim-to-configuration map.}
Table~\ref{tab:claim-map} records which measurements are paired with which
named configuration.

\begin{table}[t]
\centering
\small
\setlength{\tabcolsep}{4pt}
\caption{Claim-to-configuration map. Quality and latency are paired only
within the same named configuration.}
\label{tab:claim-map}
\begin{tabular}{lll}
\toprule
Evidence & Partition & Interpretation \\
\midrule
RULER / LongBench-v2 + E2E timing & \method{}-$128$ & quality and latency \\
RULER / LongBench-v2 + E2E timing & \method{}-$64$ & quality and latency \\
Matched candidate recall & S8/M64 & partition fidelity \\
\bottomrule
\end{tabular}
\end{table}
The \method{}-$128$ headline joins its own downstream scores with its own
serving measurements and is interpreted directly against DSA and HISA.

\section{Additional ablations}
\label{app:ablations}

Table~\ref{tab:ablations-main} collects the criterion and construction
results cited in Section~\ref{sec:ablations}. The left pane compares
partition energies at a matched $N/8$ split; the right pane compares
fixed blocks, a direct $N/64$ split, and split--merge at the $N/64$
summary budget. The subsections below expand each comparison.

\begin{table}[t]
\centering
\footnotesize
\setlength{\tabcolsep}{4pt}
\caption{Main ablations. Left: partition criteria at the $N/8$ split budget
(Top-$2{,}048$ recall, mean/P5). Right: split--merge construction at the
$N/64$ summary budget on 73 prompts; lower RelMSE is better.}
\label{tab:ablations-main}
\begin{minipage}[t]{0.46\linewidth}
\vspace{0pt}\centering
\begin{tabular}{lrr}
\toprule
Criterion ($N/8$ split) & Mean & P5 \\
\midrule
Uniform blocks & 74.66 & 31.93 \\
Per-dimension box & 74.72 & 32.11 \\
Key radius & 78.88 & 29.92 \\
\textbf{P-key} (ours) & 76.43 & 35.66 \\
P-qfull (query-cond.) & 84.61 & 49.03 \\
\bottomrule
\end{tabular}
\end{minipage}\hfill
\begin{minipage}[t]{0.52\linewidth}
\vspace{0pt}\centering
\begin{tabular}{lrr}
\toprule
Construction ($N/64$) & Recall & RelMSE \\
\midrule
Fixed-$64$ blocks & 63.26 & 23.717 \\
Direct $N/64$ split & 63.45 & 23.709 \\
\textbf{\method{}-$64$} (split$\to$merge) & \textbf{63.80} & \textbf{23.628} \\
\bottomrule
\end{tabular}
\end{minipage}
\end{table}

\subsection{Direct final-budget construction}
To isolate over-splitting before merging, we compare
fixed-$64$, a direct $N/64$ Key-SSE split, and the
$N/8\!\rightarrow N/64$ split--merge path at identical summary and candidate
budgets. The replay contains $73$ independent RULER/LongBench-v2 prompts and
bootstraps prompt-level means.

\begin{table}[t]
\centering
\small
\caption{Direct-$N/64$ ablation. Lower RelMSE is better.}
\label{tab:direct-n64}
\begin{tabular}{llrr}
\toprule
Partition & Construction & Recall (\%) & RelMSE (\%) \\
\midrule
Fixed-$64$ & uniform blocks & 63.26 & 23.717 \\
Direct $N/64$ & Key-SSE split only & 63.45 & 23.709 \\
\method{}-$64$ & split then Ward merge & \textbf{63.80} & \textbf{23.628} \\
\bottomrule
\end{tabular}
\end{table}

Table~\ref{tab:direct-n64} reports the three constructions.
Direct splitting improves mean recall by $0.191$ points over fixed blocks.
Resampling the $73$ prompts gives a $95\%$ bootstrap confidence interval of
$[0.128,0.259]$, which excludes zero.
Split--merge adds another $0.353$ points (interval $[0.285,0.421]$) and
lowers RelMSE by $0.081$ points. The latter gain remains
positive on RULER ($+0.268$), its 128K slice ($+0.229$), and LongBench-v2
($+0.400$).

\subsection{Candidate recall and the RULER gap}
\label{app:recall-gap}

Section~\ref{sec:matched-budget} uses one $128$K prompt from each RULER task,
three indexer layers, and $16$ decode queries per layer ($624$ queries).
Both arms admit $8{,}192$ candidates and are scored against a recomputed dense
Top-$2{,}048$.
\method{} is the $N/8$ Key-SSE split followed by eight rounds of target-count
merge to $N/64$, the construction behind
Figure~\ref{fig:matched-budget-recall-curve}.
The replay measures retrieval on captured states; free-generation quality
is evaluated separately in Tables~\ref{tab:ruler-128k-all} and~\ref{tab:longbench-v2}.

High-dispersion tokens are the oracle Top-$2{,}048$ whose fixed $64$-token
block has Key-SSE at or above the query's $75$th percentile.
Low-dispersion tokens are at or below the $25$th percentile.
The gold span is the tokenizer span of the reference answer.
Prompts whose span falls in the middle region dropped by the $130{,}560$-token
truncation, or past the complete $256$-token root prefix, are omitted rather
than scored as misses.
Six tasks remain, one prompt each.

\begin{table}[t]
\centering
\small
\caption{Same $N/64$ replay as Figure~\ref{fig:matched-budget-recall-curve}.
The first three rows report candidate recall (\%) against the dense
Top-$2{,}048$, overall or restricted to the indicated dispersion quartile.
The remaining rows report gold-span token coverage (\%) in the $8{,}192$
candidates. $\Delta$ is SCALE-64 minus Fixed-64 in percentage points.}
\label{tab:recall-gap}
\setlength{\tabcolsep}{4pt}
\begin{tabular}{lrrr}
\toprule
Slice & Fixed-64 & \method{}-$64$ & $\Delta$ \\
\midrule
All queries, candidate recall & 58.96 & 59.45 & +0.49 \\
High-dispersion quartile & 22.54 & 23.73 & +1.19 \\
Low-dispersion quartile & 84.03 & 83.49 & $-0.54$ \\
\addlinespace[2pt]
Single-Needle 1, gold span & 0.0 & 41.7 & +41.7 \\
Single-Needle 2, gold span & 2.1 & 2.1 & 0.0 \\
Multi-Key 1, gold span & 0.0 & 0.0 & 0.0 \\
Multi-Key 2, gold span & 0.0 & 0.0 & 0.0 \\
Multi-Value, gold span & 12.5 & 41.1 & +28.6 \\
Multi-Query, gold span & 1.6 & 18.4 & +16.8 \\
\bottomrule
\end{tabular}
\end{table}

Paired query-level bootstrap intervals for the three recall deltas are
$[0.41, 0.57]$, $[1.02, 1.35]$, and $[-0.64, -0.46]$.
The gold-span rows are $48$ queries from a single prompt, so they locate the
effect on the traces behind the recall curve.
They are not a second RULER sample.
After reranking to Top-$2{,}048$, SCALE-64 retains the complete answer span
for $5/48$ Single-Needle 1 queries and $2/48$ Multi-Value queries, versus
$0/48$ for Fixed-64 in both tasks. Both methods retain no complete span
on the other four tasks.
Multi-Key 1 and Multi-Key 2 remain uncovered by both indexes.

\subsection{Offline criterion ablation}
\label{app:pqfull}

Before selecting P-key for serving, we replayed \nEvalRows{} teacher-forced
query rows at \nLayers{} layers and compared several partition energies at a
matched $N/8$ split budget.
P-qfull scores each candidate split using the actual indexer scores of
saved calibration queries, so it shows an optimistic ceiling for a
query-aware partition. That computation needs a dense score against every
token and cannot be performed before queries arrive; \method{} therefore
does not use it.
Table~\ref{tab:criterion-appendix} restates this comparison: key-variance
(P-key) raises mean recall from $74.66$ to $76.43$ and the fifth percentile
from $31.93$ to $35.66$, while key radius has a higher mean but a worse tail
($29.92$).
Table~\ref{tab:atom} coarsens the minimum atom from one token to four.
P-key drops only from $76.43$ to $75.93$, whereas P-qfull drops from
$84.61$ to $77.67$; the serving path therefore keeps a one-token atom.

\begin{table}[t]
\centering
\small
\caption{Offline criterion ablation at matched split count and candidate
budget.  P-qfull is not the serving method.}
\label{tab:criterion-appendix}
\begin{tabular}{lrr}
\toprule
Criterion & Mean (\%) & P5 (\%) \\
\midrule
Uniform $K{=}8$ & 74.66 & 31.93 \\
Per-dimension box & 74.72 & 32.11 \\
Key variance & 76.43 & 35.66 \\
Key radius & 78.88 & 29.92 \\
P-qfull (ours, split only) & 84.61 & 49.03 \\
\bottomrule
\end{tabular}

\end{table}

\begin{table}[t]
\centering
\small
\caption{Offline effect of increasing the minimum atom from one to four
tokens.}
\label{tab:atom}
\begin{tabular}{lrr}
\toprule
Criterion & Atom $1$ & Atom $4$ \\
\midrule
Per-dimension box & 74.72 & 74.71 \\
Key variance & 76.43 & 75.93 \\
Key radius & 78.88 & 76.71 \\
P-qfull & 84.61 & 77.67 \\
\bottomrule
\end{tabular}

\end{table}

\section{Offline exact-path \texorpdfstring{$\lambda$}{lambda} precision}
\subsection{How many \texorpdfstring{$\lambda$}{lambda}-bracketing rounds are needed?}
\label{sec:lambda-steps}

This appendix records an offline precision study for the \emph{exact}
S8/M64 construction.
Its solid curves use query-conditioned score energies, and the post-merge
curve uses the earlier $\alpha\lambda$ threshold-merge prototype.
They therefore do not evaluate the deployed P-key target-count merge or the
relaxed S32/M128 schedule; only the dotted synthetic curves use key-space
energies.
We retain the study because it motivates the six-round cap used by the exact
path.

\begin{figure}[t]
\centering
\includegraphics[width=\linewidth]{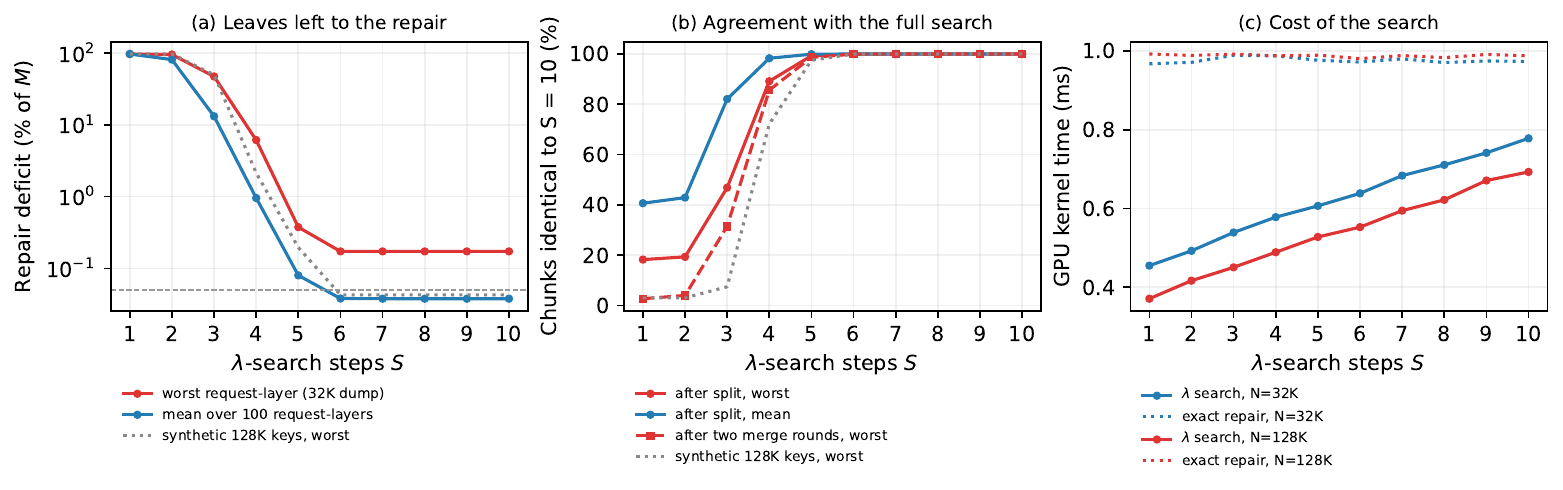}
\caption{Truncating the $\lambda$ search.
$S$ is the number of bracketing rounds; each round evaluates $16$ interior
$\lambda$ values in parallel, with one dynamic program per value, and the
reference $S{=}10$ brackets $\lambda$ to a relative width of $10^{-12}$.
(a)~Fraction of the $M{=}N/8$ chunks that the repair has to create, over $100$ request-layers of the DeepSeek-V3.2 dump.
(b)~Fraction of chunks identical to the $S{=}10$ partition, after the split
and after two synchronous rounds of the legacy threshold merge.
The dotted gray curves repeat the worst case on synthetic $128$K keys with key-space energies.
{(c)~Measured GPU kernel time for the search plus final dynamic program, and for exact repair plus leaf emission. Each point is the median of 10 post-warm-up samples for each of the two synthetic key distributions (20 samples pooled); all rounds, including $S{=}10$ at $128$K, are measured. Panels (a,b) retain the original partition-agreement data.}}
\label{fig:lambda-steps}
\end{figure}

The split has two parts that could each be blamed for its cost: bracketing the
per-leaf penalty $\lambda$, and spending the leftover budget.
Section~\ref{sec:method} maintains a lower endpoint that yields more than
$M$ leaves and an upper endpoint that yields at most $M$ leaves.
Each round evaluates $16$ interior $\lambda$ values and retains the
sub-bracket containing the leftmost feasible transition; it then repairs the
remaining deficit by splitting the leaf with the largest Ward gain until the
count is exactly $M$.
The serving implementation runs both parts on the GPU: one fused dynamic
program evaluates each candidate $\lambda$, a round shrinks the bracket by
$17\times$, and the exact repair is one radix selection over the frontier
without a host round trip.
Ten steps take the bracket to a relative width of $10^{-12}$.
Since the leaf count is a step function of $\lambda$, the program at the
chosen feasible $\lambda$ returns $N_{\mathrm{split}}\le M$ leaves and the
repair creates the other $M-N_{\mathrm{split}}$
(Figure~\ref{fig:lambda-steps}a).
The repair is exact with respect to the budget but greedy with respect to the objective, so it is not obvious how much of the search can be handed to it.
We truncate the search at $S\in\{1,\dots,10\}$ steps and compare against $S{=}10$.

\textbf{Data.}
The sweep dump of $18$ September 2026 stores, for $20$ layers of
DeepSeek-V3.2~\citep{deepseekai2025deepseekv32pushingfrontieropen} and $5$
RULER~\citep{hsieh2024ruler} requests of about $32$K tokens, the FP8 indexer
keys and $16$ query rows per request.
We rebuild the indexer score of each saved row against every key and use the $16$ rows as the calibration set, so the energies are query-conditioned indexer scores of the same form as in Section~\ref{sec:protocol}, but the rows are the saved decode rows rather than $32$ strided prefill states.
This gives $100$ request-layer score fields with $M$ between $4{,}000$ and $4{,}064$.
Because the search only sees the tree energies, we also repeat the sweep on synthetic $128$K FP8 keys with key-space energies, three seeds each of a segmented and a uniform key distribution, to check that the conclusion is not specific to $32$K or to score energies.

\textbf{Six rounds reproduce the full search.}
From $S{=}6$ on, $\lambda$ moves by less than $7\times10^{-5}$ relative to
its $S{=}10$ value, the program returns the same leaf count, and the
partition is identical on all $100$ request-layers after the split and on all
but one after two merge rounds, where two chunks differ because the merge
threshold $\alpha\lambda$ moved with $\lambda$
(Figure~\ref{fig:lambda-steps}b).
Rounds $7$--$10$ refine a $\lambda$ value that no longer changes any leaf.
The residual deficit at $S{=}10$, at most $0.17\%$ of $M$ and $0.04\%$ on average, is a property of the step function and not of the search; the repair spends it.
The synthetic $128$K sweep gives the same picture: identical partitions from six steps on, with a residual deficit of up to $0.32\%$ on uniform keys.

\textbf{Below six steps the repair is no longer a substitute.}
At $S{=}5$ the deficit is still small, at most $0.38\%$, but the worst request-layer already has $0.7\%$ of its chunks changed after the split and $1.3\%$ after merging.
At $S{=}4$ the deficit reaches $6\%$ and the worst-case agreement falls to $89\%$ after the split and $86\%$ after merging; on the synthetic $128$K keys it falls to $72\%$.
The reason is the one that motivated the dynamic program in Section~\ref{sec:method}.
The repair ranks frontier leaves by their immediate Ward gain, whereas the Lagrange program also credits the gains that become reachable below a split.
When the deficit is a handful of leaves the two rankings agree; when the repair has to make hundreds of decisions it drifts away from the Lagrangian optimum.
Cheap repair therefore does not license an arbitrarily coarse
$\lambda$ bracket.

\textbf{Stopping on the leaf count.}
The natural stopping rule is not the width of the bracket but the deficit it leaves: stop once the feasible end of the bracket returns $N_{\mathrm{split}}\ge(1-\tau)M$ leaves.
The GPU implementation records that count in the same kernel that updates the bracket and raises a device-side flag, so later steps return immediately without changing the captured launch sequence.
With $\tau{=}0$, which accepts only an exact hit $N_{\mathrm{split}}{=}M$, the flag fires on $23$ of the $100$ request-layers by step $5$ and on $35$ by step $6$.
With $\tau{=}0.05\%$ and a cap of six steps the search averages $5.4$ steps and the partition is identical to $S{=}10$ on every request-layer; $\tau{=}0.1\%$ saves another $0.2$ steps on average and changes up to $0.2\%$ of the chunks on a few request-layers.
The exact path uses six steps with $\tau{=}0.05\%$.
The relaxed S32/M128 path deliberately uses two fixed rounds and no repair;
its quality and timing are reported as a separate systems configuration,
not inferred from this precision study.

\textbf{What is saved.}
Figure~\ref{fig:lambda-steps}c puts the cost in absolute terms.
{Reducing the search from ten to six rounds saves
$0.140$~ms at $32$K and $0.140$~ms at $128$K.
Exact repair plus leaf emission takes $0.967$--$0.989$~ms
at $32$K and $0.981$--$0.992$~ms at $128$K.
These values sum CUDA kernel durations within the corresponding stage;
host dispatch gaps are excluded.}
These are kernel times of the split stage inside the serving prefill path, not time to first token, and the split stage is not the largest part of that path.
The ablation settles the precision question rather than the systems question:
the $\lambda$ bracket needs about six $17$-way rounds, after which the exact
repair, not further search, is the right way to spend the leftover budget.

\section{Measurement protocol and provenance}
\label{app:protocol}

\textbf{Operator timing.}
Each optimized operator is validated against a semantic reference before
timing.
Partition-construction stages use $10$ measured CUDA-event samples after
warm-up; selection operators report the median CUDA-event time after warm-up.
CUDA events surround only the operation under test, followed by an explicit
synchronization.
We report the median over those samples.

\textbf{End-to-end timing.}
Each arm runs in a fresh server process with no competing GPU process.
The model, image, tensor parallelism, context limit, static memory fraction,
chunk size, request order, and input IDs are fixed.
TTFT is client submission to the first streamed token.
TPOT is the elapsed time between first and final output tokens divided by the
number of output-token intervals.
CUDA-graph and eager measurements are never mixed in the same decode ranking.

\textbf{Quality.}
RULER and LongBench-v2 predictions are stored per prompt with source ID,
prompt length, generated text, score, and elapsed time.
Comparisons are paired on common source IDs.
Every generated table is accompanied by a JSON provenance record containing
the source tree hash, launch arguments, environment delta, raw result paths,
hardware, and generation timestamp.

\begingroup
\subsection{LongBench-v2 subset selection}
\label{app:longbench-split}

We exclude 102 questions because they had been reserved for an earlier
static-index calibration experiment, leaving a common 401-question
comparison set. The exclusion comprises 96 development/calibration and
six validation questions; these names do not imply that SCALE's S/M
parameters were tuned on them. Archived calibration manifests contain
these same 102 IDs, with no overlap with the 401 evaluation IDs, and
establish the split before the reported SCALE comparisons.

The selector uses the benchmark's supplied difficulty (Easy/Hard) and
length (Short/Medium/Long) labels, forming six strata. Within each stratum,
it sorts samples by SHA-256 of the sample ID inside each domain, then
cycles through domains in lexicographic order, skipping exhausted domains.
The first 16 samples form the development/calibration split and the next
sample the validation split. Excluding these 17 IDs from each stratum
leaves 401 questions in original dataset order. The retained Easy/Hard
counts are 42/104 (Short), 71/110 (Medium), and 28/46 (Long).
This is equal-count exclusion across strata, not proportional sampling.
The selection uses metadata and IDs, independently of method predictions
or accuracy. We provide the sample-ID manifest and a standalone selector
with the accompanying source. The fixed split makes comparisons
reproducible; it should not be interpreted as an assertion that the
401-question set was untouched throughout subsequent method development.
\endgroup

\section{End-to-end serving measurements}
\label{app:supp-performance}

\makeatletter
\setlength{\@fptop}{0pt}
\setlength{\@fpsep}{12pt}
\setlength{\@fpbot}{0pt plus 1fil}
\makeatother

Table~\ref{tab:todo-prefill} is the $128$K serving point used in
Section~\ref{sec:systems}: one $128$K prompt and $128$ generated tokens on
{TP8 with BF16 KV cache and CUDA graphs.}
\method{}-$128$ reduces DSA TTFT from \EteDsaTtft{}~s to
\EteRelaxedTtft{}~s (a \EteRelaxedTtftGain{}\% reduction), with decode TPOT
\EteRelaxedTpot{}~ms versus \EteDsaTpot{}~ms.
{Matched-summary HISA-$128$ has lower TTFT
(\EteHisaOneTwoEightTtft{}~s);}
{\method{}-$128$ has the lower TPOT of the two hierarchical methods.}
\method{}-$64$ raises pooled RULER accuracy from {$65.6$ to $83.5$} over
HISA-64 while cutting DSA TTFT by \EteRelaxedSEightTtftGain{}\%
(\EteDsaTtft{}~s to \EteRelaxedSEightTtft{}~s).

\begin{table}[t]
\centering
\small
\caption{{Serving latency for a 128K prompt and 128 generated tokens (TP8, BF16 KV cache, batch one, CUDA graphs). SCALE includes its standard final-chunk flat DSA indexing strategy. Hierarchical methods use an $8{,}192$-token candidate budget and refine to $2{,}048$ tokens.}}
\label{tab:todo-prefill}
\label{tab:todo-decode}
\resizebox{0.8\linewidth}{!}{%
\begin{tabular}{lrrrrr}
\toprule
Method & TTFT (s) & $\Delta$ vs.\ DSA & TPOT (ms) & Output tok/s & $\Delta$ vs.\ DSA \\
\midrule
DSA & {20.963} & {+0.0\%} & {15.066} & {66.4} & {+0.0\%} \\
HISA-$64$ & {12.454} & {-40.6\%} & {14.487} & {69.0} & {-3.8\%} \\
HISA-$128$ & {12.230} & {-41.7\%} & {14.460} & {69.2} & {-4.0\%} \\
\method{}-$64$ & {13.120} & {-37.4\%} & {13.855} & {72.2} & {-8.0\%} \\
\method{}-$128$ & {12.960} & {-38.2\%} & {14.130} & {70.8} & {-6.2\%} \\
\bottomrule
\end{tabular}}
\end{table}

\section{Expanded downstream, latency, and memory comparisons}
\label{app:expanded}
\begingroup

\subsection{Protocol and result aggregation}
\label{app:expanded-protocol}

The expanded comparison follows the model and hardware setup in
Section~\ref{sec:protocol}, with batch size one, 131,072 input tokens,
128 output tokens, 8,192-token prefill chunks, and disabled Radix Cache.
The candidate/refinement budgets are $C=8,192$ and $K=2,048$, except the
explicit direct-block ablation below. Accuracy uses 364 RULER prompts
(182 each at 32K and 128K) and the same 401 LongBench-v2 questions.
Reported quality values are from the corresponding completed quality
evaluations; timing runs use controlled inputs separately.

TTFT includes client request submission through the first streamed token.
TPOT is the time from the first to the final output token divided by 127.
The granularity sweep uses five measured requests after two warm-ups;
the richer-summary timing batch uses four after one warm-up.
We report the updated quality, TTFT, TPOT, and memory results for the
evaluated configurations. SCALE includes flat DSA indexing of the final
prompt chunk as part of its standard serving strategy; MLA remains sparse
over the selected tokens. Effective summary storage, reserved summary
capacity, and total peak GPU memory are reported separately.
Small timing differences are descriptive and are not significance claims.

For SCALE, S32/M128, S8/M64, S2/M16, S4/M8 and S2/M4 are the
configurations at nominal granularities 128, 64, 16, 8 and 4.
Relaxed construction can emit fewer summaries than the nominal capacity,
so effective payload does not necessarily scale exactly as $N/y$.
Table~\ref{tab:expanded-granularity} reports this complete sweep.

\begin{table}[t]
\centering\small
\setlength{\tabcolsep}{4pt}
\caption{{Expanded quality--latency comparison on DeepSeek-V3.2. Each row reports an evaluated inference configuration, including its attention policy. SCALE includes final-chunk flat DSA indexing. Effective summary storage is in MiB/GPU and excludes reserved capacity and partition-construction workspace. The additional baselines are adaptations described in Appendix~\ref{app:other-baselines}.}}
\label{tab:expanded-granularity}
\begin{tabular}{lrrrrr}
\toprule
Configuration & RULER (\%) & LB-v2 (\%) & TTFT (s) & TPOT (ms) & Summary \\
\midrule
HISA-128 & 56.10 & 46.90 & 12.230 & 14.460 & 7.86 \\
SCALE-128 & 77.40 & 49.60 & 12.960 & 14.130 & 7.80 \\
HISA-64 & 65.60 & 46.40 & 12.454 & 14.487 & 15.73 \\
SCALE-64 & 83.50 & 50.40 & 13.120 & 13.855 & 15.69 \\
HISA-16 & 82.90 & 49.10 & 12.939 & 14.702 & 62.91 \\
SCALE-16 & 86.20 & 51.10 & 13.860 & 15.220 & 47.62 \\
HISA-8 & 85.10 & 49.60 & 13.550 & 14.878 & 125.81 \\
SCALE-8 & 86.20 & 50.40 & 13.905 & 16.686 & 96.47 \\
LongCat-HI-style-8 & 58.11 & 45.64 & 14.849 & 16.698 & 126.75 \\
HISA-4 & 86.10 & 49.40 & 14.946 & 15.356 & 251.63 \\
SCALE-4 & 86.00 & 50.40 & 15.070 & 16.840 & 110.48 \\
QSA-style-4 & 86.51 & 48.38 & 13.505 & 14.383 & 251.63 \\
\bottomrule
\end{tabular}
\end{table}

\begin{table}[t]
\centering\small
\setlength{\tabcolsep}{4pt}
\caption{{Memory components for the expanded sweep. All columns except the last are MiB/GPU; the last is sampled peak GPU memory in GiB/GPU. We report the maximum across TP8 ranks. Effective summaries, allocated summary capacity, and total peak GPU memory are separate quantities; summary savings do not imply lower total memory.}}
\label{tab:expanded-memory}
\begin{tabular}{lrrr}
\toprule
Configuration & Summary pool & Effective & Peak (GiB) \\
\midrule
HISA-128 & 42.27 & 7.86 & 122.10 \\
SCALE-128 & 34.89 & 7.80 & 126.57 \\
HISA-64 & 82.07 & 15.73 & 122.04 \\
SCALE-64 & 61.43 & 15.69 & 126.71 \\
HISA-16 & 320.92 & 62.91 & 122.42 \\
SCALE-16 & 220.66 & 47.62 & 130.61 \\
HISA-8 & 640.37 & 125.81 & 122.74 \\
SCALE-8 & 433.46 & 96.47 & 128.34 \\
LongCat-HI-style-8 & 640.37 & 126.75 & 122.74 \\
HISA-4 & 1278.77 & 251.63 & 125.76 \\
SCALE-4 & 859.06 & 110.48 & 136.26 \\
QSA-style-4 & 1278.77 & 251.63 & 126.25 \\
\bottomrule
\end{tabular}
\end{table}

Effective summary storage counts valid FP8 summary rows and their scales.
The allocated summary pool includes unused capacity.
Memory instrumentation runs separately
from the principal latency measurements, and components are reported as the
maximum across TP8 ranks. The full-device peaks in
Table~\ref{tab:expanded-memory} retain the reconciled sweep's one-second
sampling convention and may miss transient peaks.

At comparable RULER accuracy, SCALE-16 has $7.3\%$ lower TTFT
($13.860$ versus $14.946$~s) and uses $81.1\%$ less effective summary storage
than HISA-4 ($47.62$ versus $251.63$ MiB/GPU), but its sampled total peak is
higher ($130.61$ versus $125.76$ GiB/GPU). For SCALE-64 versus HISA-16,
the summary pools are $61.43$ versus $320.92$ MiB/GPU. These comparisons separate summary
compression from total serving-memory costs. The batch-one experiments
do not establish performance under continuous batching.

\subsection{Richer summaries within DSA refinement}
\label{app:rich-summaries}

The original box/radius partition ablation changes where chunks split;
the experiment here instead changes how fixed chunks are scored and selected.
Both adaptations retain the pretrained DSA token-level indexer and the same
$C=8,192$ candidate and $K=2,048$ final-token budgets.
UNIQUE-style augments the mean with a scalar within-chunk dispersion,
$\sigma_b=\sqrt{|b|^{-1}\sum_{t\in b}\|k_t-\mu_b\|_2^2}$, and scores
\[
\sum_h w_{i,h}\operatorname{ReLU}
 \left(q_{i,h}^{\top}\mu_b+\alpha\|q_{i,h}\|_2\sigma_b\right),
\qquad \alpha=0.5.
\]
This is a DSA adaptation of dispersion-corrected summary scoring
\citep{deng2026unique}; $\alpha=0$ recovers mean-only HISA scoring.
QUEST-style uses per-dimension key minima and maxima to form the
query-dependent extremal score before the same token-level refinement
\citep{Tang2024Query}. Our implementation stores its extrema in FP32;
the reported storage is specific to this implementation and precision.
Both labels indicate adapted scoring mechanisms, not complete native systems.

\begin{table}[t]
\centering\small
\setlength{\tabcolsep}{4pt}
\caption{{Richer-summary comparison within DSA. Accuracy is in \%, TTFT in
seconds, TPOT in ms/token, and effective summaries in MiB/GPU.
Rows report the evaluated inference configurations; SCALE uses its
standard final-chunk indexing strategy.}}
\label{tab:rich-summaries}
\begin{tabular}{lrrrrr}
\toprule
Method & RULER & LB-v2 & TTFT & TPOT & Summary \\
\midrule
HISA-64 (mean) & 65.6 & 46.4 & 12.454 & 14.487 & 15.73 \\
UNIQUE-style (mean+$\sigma$) & 62.0 & 45.1 & 13.311 & 14.407 & 16.20 \\
QUEST-style (min/max) & 60.2 & 45.4 & 18.340 & 14.550 & 122.00 \\
SCALE-64 (mean) & 83.5 & 50.4 & 13.120 & 13.855 & 15.69 \\
\bottomrule
\end{tabular}
\end{table}

The nonzero variance correction can favor high-variance but query-irrelevant
chunks, and signed DSA head weights mean an extremal per-head score need
not bound the aggregate in the same way as a single-head dot product.
The results favor adaptive means at the evaluated settings; they do not
establish an inherent disadvantage of richer summaries or a tuned optimum
over correction coefficients. Table~\ref{tab:expanded-memory} reports
reserved summary capacity and total peak GPU memory separately from
effective summary payload.

\subsection{LongCat-HI adaptation and direct block-selection ablation}
\label{app:other-baselines}

LongCat-HI-style uses eight-token summary sub-blocks and 128-token pages
\citep{zan2026longcatsparseattention}. We select 64 pages, giving 8,192
candidates, followed by the existing DSA refinement to 2,048 tokens.
This reduces the original long-context setting of 1,024 pages to match
our candidate budget. It does not reproduce the full native system's
streaming-aware and cross-layer indexing mechanisms.

QSA uses a trained block-level indexer and a backbone trained with
block-sparse attention~\citep{qiu2026designqwen38nextarchitectureevaluation}.
Its native system is therefore not a drop-in replacement for the frozen
DeepSeek indexer. HISA-4 is our controlled fine-block baseline with identical
token-level refinement. Separately, the QSA-style mechanism ablation selects
four-token blocks directly using the frozen DeepSeek indexer, without the
8,192-to-2,048 token refinement stage. It is not an evaluation of native QSA.

\begin{table}[t]
\centering\small
\caption{{Additional same-backbone adaptations. The
direct-block row has a different retrieval mechanism and is a mechanism
ablation; the HISA row retains candidate refinement. Latency uses the
matched 128K-input, 128-output workload.}}
\label{tab:other-baselines}
\begin{tabular}{lrrrrr}
\toprule
Method & RULER (\%) & LB-v2 (\%) & TTFT (s) & TPOT (ms) & Summary (MiB) \\
\midrule
HISA-4 & 86.10 & 49.40 & 14.946 & 15.356 & 251.63 \\
LongCat-HI-style (8) & 58.11 & 45.64 & 14.849 & 16.698 & 126.75 \\
QSA-style direct blocks (4) & 86.51 & 48.38 & 13.505 & 14.383 & 251.63 \\
\bottomrule
\end{tabular}
\end{table}

The direct-block ablation has higher RULER accuracy than default SCALE-64,
but lower LongBench-v2 accuracy, higher TTFT, and larger summaries.
This further illustrates why no single configuration dominates every
quality, latency, and memory metric. Additional adaptation latencies use
five requests after two warm-ups, excluding separately instrumented
memory runs.
\endgroup

\section{Logical intervals and physical KV pages}
\label{app:pages}
\begingroup

SCALE stores each logical interval as its start position, length, and mean
index-key summary, independently of the physical 64-token page allocator.
Splitting and merging do not relocate KV entries. Selected intervals and
their cumulative lengths yield candidate logical positions $t$; the request
page table maps these to page $P[\lfloor t/64\rfloor]$ and slot $t\bmod64$.
The fused decode stage expands candidates, loads paged index keys, and
rescores them without materializing an intermediate gathered-key buffer.
Interval $[0,72)$ loads 64 valid rows from one page and eight from the next;
it need not be padded to 128 tokens. An index-key page holds 8,448 bytes:
$64\times128$ FP8 values and 64 FP32 scales. With $C=8,192$, the logical
key-and-scale payload is 1,081,344 bytes, independent of interval alignment.
Transaction granularity and caching can still change actual memory traffic.

\begin{table}[t]
\centering\small
\setlength{\tabcolsep}{4pt}
\caption{{Physical-page controls within the SCALE pipeline. Targets are nominal interval budgets; relaxed counts may be smaller. These are separate controlled partition configurations, not the default quality points in Table~\ref{tab:expanded-granularity}.}}
\label{tab:page-alignment}
\begin{tabular}{lrrrrrr}
\toprule
Partition & Target & RULER (\%) & Pages & TTFT (s) & TPOT (ms) & Fused ($\mu$s) \\
\midrule
Unrestricted S8/M64 & $N/64$ & 70.70 & 139.17 & 13.157 & 13.866 & 9.781 \\
Fixed 64-token intervals & $N/64$ & 68.36 & 129.00 & 13.107 & 13.861 & 9.845 \\
Unrestricted S64/M128 & $N/128$ & 61.16 & 129.67 & 12.982 & 13.623 & 9.721 \\
Page-aligned S64/M128 & $N/128$ & 59.69 & 129.00 & 12.987 & 13.677 & 9.721 \\
\bottomrule
\end{tabular}
\end{table}

We compare unrestricted partitions, page-aligned adaptive partitions, and
a fixed-page control inside the same SCALE selection and fused-rescoring
pipeline, with $C=8,192$ and $K=2,048$. For a page-divisible prefix,
exactly $N/64$ nonempty whole-page intervals force the fixed 64-token
partition. We therefore compare unrestricted and fixed-page controls at
target $N/64$, and unrestricted and page-aligned adaptive controls at
target $N/128$. Relaxed construction can realize fewer than these targets.
The fixed-page control is implemented within SCALE; it is not the independent
HISA implementation. These are separate controlled partition experiments,
so their accuracy values are not substituted for the default sweep.

At target $N/64$, unrestricted intervals touch $7.9\%$ more distinct pages,
with a 2.34-point higher aggregate RULER score and nearly identical TPOT
($13.866$ versus $13.861$ ms). At target $N/128$, the page-count increase is
$0.52\%$, with a 1.47-point aggregate accuracy improvement. Fused expansion
and rescoring take $9.781$ versus $9.845$ $\mu$s/layer at $N/64$, and
$9.721$ $\mu$s/layer for both $N/128$ configurations. These measurements
include address translation and key loading; there is no separate
key-gather stage whose cost is omitted.

All end-to-end configurations use TP8, batch one, 131,072
input tokens and 128 output tokens. These partition controls use hierarchical
indexing in every eligible prefill chunk. TTFT and TPOT are medians of five
runs after two warm-ups. RULER
scores come from the completed 364-example evaluations of these partition
configurations. Page counts and fused-stage times use controlled replay
of shared captured queries and keys from one 128K RULER prompt, at layers
0, 30 and 50 over four decode steps. We average per-state medians of
30 CUDA-graph repetitions, with cache eviction outside the timed region.
Across all 48 partition--state comparisons, fused and reference paths
preserve candidate indices, rescoring results, and final Top-$K$ sets.
This evidence supports compatibility with paged caches at batch one;
it does not establish continuous-batching performance.
\endgroup

\end{document}